\documentclass[11pt,a4paper]{article}

\usepackage[utf8]{inputenc}
\usepackage[T1]{fontenc}
\usepackage{lmodern}

\usepackage[margin=2.5cm]{geometry}
\usepackage{amsmath,amssymb,bm}
\usepackage{graphicx}
\usepackage{multirow}
\usepackage{array}
\usepackage{booktabs}
\usepackage{siunitx}
\usepackage{natbib}
\usepackage[hidelinks]{hyperref}

\graphicspath{{figures/}}

\newcommand{\xHR}{\mathbf{x}_{\mathrm{HR}}}
\newcommand{\xLR}{\mathbf{x}_{\mathrm{LR}}}
\newcommand{\Dop}[1]{\mathcal{D}_{\mathrm{#1}}}

\title{Impact of coarse-graining operators on generative perfect-prognosis statistical downscaling}

\author{%
Rachid El Montassir\textsuperscript{a,b}\thanks{Corresponding author: R. El Montassir, \texttt{elmontassir@cerfacs.fr}} ,
Sébastien Guillon\textsuperscript{d},
Julien Boé\textsuperscript{a,b},
Luciano Drozda\textsuperscript{a,b},\\
Olivier Pannekoucke\textsuperscript{c},
Aya Trabelsi\textsuperscript{d},
Hiba Omrani\textsuperscript{d}
\\[1em]
\small
\textsuperscript{a}Cerfacs, Toulouse, France\\
\textsuperscript{b}Univ. Toulouse, CNRS/Cerfacs/IRD, CECI, Toulouse, France\\
\textsuperscript{c}Météo-France, CNRS, Univ. Toulouse, CNRM, Toulouse, France\\
\textsuperscript{d}TotalEnergies OneTech, Palaiseau, France
}

\date{}

\begin{document}

\maketitle

\begin{abstract}
Statistical downscaling models are commonly trained using the perfect prognosis approach, where coarse predictors are obtained from reanalysis or by artificially degrading high-resolution fields, yet the degradation procedure itself is rarely treated as an explicit experimental factor. We compare degradation operators from three families: spectral low-pass filtering, area averaging, and bilinear interpolation. We degrade fields to a common nominal resolution of about 250\,km (\(2.25^{\circ}\) on the global grid) and train conditional flow-matching models under otherwise identical configurations. The main experiment uses the Copernicus European Regional ReAnalysis (CERRA; 5.5\,km) on a projected Cartesian grid, covering surface solar radiation, 2-m temperature, precipitation, and 10-m wind components. It includes a matched-configuration evaluation for each operator and a cross-operator evaluation that quantifies the model's sensitivity to a change in the coarse-predictor construction between training and inference. A complementary experiment on the fifth-generation ECMWF global reanalysis (ERA5; \(0.25^{\circ}\)) performs the comparison directly on the native longitude-latitude grid, where the low-pass operator is implemented in spherical-harmonic space. Low-pass filtering consistently performed best. Cross-operator evaluation shows that models are sensitive to a change of degradation procedure: the low-pass-trained model is the most sensitive to operator mismatch, while bilinear interpolation is the most robust despite being the weakest operator. Low-pass filtering is therefore a good default choice when the coarse-graining operator is not otherwise constrained.\footnote{This Work has been submitted to AMS-AIES journal. Copyright in this Work may be transferred without further notice.}
\end{abstract}

\section{Introduction}\label{sec:introduction}
High-resolution climate information is increasingly needed for climate impact assessment, yet reanalyses and global models remain too coarse to resolve local-scale variability. Statistical and machine-learning downscaling methods address this gap by learning a mapping from coarse predictors to high-resolution fields. Deterministic approaches have demonstrated moderate skill for temperature, precipitation, and other meteorological variables~\citep{bano-medinaConfigurationIntercomparisonDeep2020,bano-medinaSuitabilityDeepConvolutional2021,bano-medinaDownscalingMultimodelClimate2022,rampalHighresolutionDownscalingInterpretable2022,damianiExploringSuperresolutionSpatial2024}. Generative approaches have more recently been used to represent fine-scale variability probabilistically, including generative adversarial networks and diffusion models~\citep{stengelAdversarialSuperresolutionClimatological2020,lingDiffusionModelbasedProbabilistic2024,wattGenerativeDiffusionbasedDownscaling2024,hessFastScaleadaptiveUncertaintyaware2025,schmidtGenerativeFrameworkProbabilistic2025}. These studies differ in their modelling strategies, but they share a common requirement: the coarse predictor must carry the information from which the unresolved fine-scale structure is inferred. Here, we focus on this input representation rather than on the choice of downscaling architecture.

The information available to a statistical downscaling model depends not only on the nominal resolution of its coarse predictor, but also on how that predictor is constructed. In perfect prognosis approaches, a high-resolution field is transformed into a coarse-resolution field that serves as the predictor, while the original high-resolution field is retained as the reference~\citep{maraunStatisticalDownscalingBias2018,rampalHighresolutionDownscalingInterpretable2022,wattGenerativeDiffusionbasedDownscaling2024}. The resulting downscaling problem therefore depends on the degradation procedure used to construct the coarse field.

Despite the importance of constructing the coarse predictor, studies of statistical and machine-learning downscaling generally focus on the model formulation and its performance for a prescribed input representation~\citep{najafiMachineLearningClimate2026}; the effect of changing the degradation procedure is less directly isolated. This makes it difficult to distinguish issues or artefacts arising from the model itself from those arising from the degradation operator. The choice of degradation procedure itself also varies widely and is rarely discussed as such: bilinear interpolation is the most common choice~\citep{legasaAssessingThreePerfect2023,reyes-elguetaObservationalUncertaintyDeep2026,gonzalez-abadAreDeepLearning2025,bano-medinaSuitabilityDeepConvolutional2021,bano-medinaDownscalingMultimodelClimate2022,rampalHighresolutionDownscalingInterpretable2022,wattGenerativeDiffusionbasedDownscaling2024,duzenliAssessingUtilityStatistical2026}; conservative interpolation followed by moving-average smoothing is used in some RCM-emulator studies~\citep{douryRegionalClimateModel2023,dourySuitabilityConvolutionalNeural2024}; conservative averaging~\citep{schmidtGenerativeFrameworkProbabilistic2025} is also used; and sometimes the procedure is not specified~\citep{lingDiffusionModelbasedProbabilistic2024}. In image super-resolution, the degradation kernel used to construct the low-resolution inputs is known to differ from the degradation encountered in practice, and this mismatch limits reconstruction quality~\citep{wangRealESRGANTrainingRealWorld2021}. In downscaling, by contrast, regridding tools and most studies treat coarse-graining as a technical detail: bilinear interpolation or conservative averaging is applied without examining the impact of this choice on the resulting predictor.

In this study, we compare different degradation methods: spectral low-pass filtering, area averaging, and bilinear interpolation, applied to fields from the Copernicus European Regional ReAnalysis (CERRA; \SI{5.5}{\kilo\metre}, regional; \citealp{ridalCERRACopernicusEuropean2024}) and the fifth-generation ECMWF global reanalysis (ERA5; \(0.25^{\circ}\), global; \citealp{hersbachERA5GlobalReanalysis2020,hersbachERA5HourlyData2023}), with a common target coarse resolution. The experiments cover surface shortwave radiation, 2-m air temperature, precipitation, and 10-m wind components, providing variables with different spatial and statistical characteristics. In addition to evaluating models with matching degradation procedures during training and testing, we perform cross-operator experiments in which models trained with one procedure are evaluated using predictors constructed with another. This allows us to examine both the direct effect of the degradation procedure and the sensitivity associated with changing the coarse-predictor representation between training and inference.

This study addresses three questions:
\begin{enumerate}
\item How do different degradation procedures modify the statistical and spectral characteristics of coarse predictors at the same nominal resolution?
\item How does the degradation procedure affect the reconstruction and probabilistic performance of an otherwise identical generative downscaling model?
\item How robust is the downscaling model when the degradation procedure used to construct the predictor differs between training and inference?
\end{enumerate}

By treating the construction of the coarse predictor as an explicit experimental factor, this study separates the information retained by the degradation procedure from the ability of the downscaling model to reconstruct fine-scale variability.

The remainder of the paper is organised as follows. Section~\ref{sec:methods} describes the data, the coarse-graining operators, the generative model, and the evaluation protocol. Section~\ref{sec:results} reports the direct effect of the degradation operator, its impact on the learned downscaling model, and the regional ERA5 experiment. Section~\ref{sec:conclusion} concludes. Appendices~A and~B provide the operator definitions and additional figures.
\section{Methods}\label{sec:methods}
This section describes the experimental framework used to isolate the effect of the coarse-graining operator on generative downscaling. Section~\ref{subsec:data} presents the datasets and the variables considered, Section~\ref{subsec:methods_framework} the experimental design, Section~\ref{subsec:methods_operators} the construction of the coarse predictor and the coarse-graining operators, Section~\ref{subsec:methods_padding} the treatment of finite-domain boundaries for spectral filtering, Section~\ref{subsec:methods_model} the conditional flow-matching model, and Section~\ref{subsec:methods_metrics} the evaluation diagnostics and cross-operator protocol.
\subsection{Data}\label{subsec:data}
Two reanalysis datasets are used as high-resolution (HR) reference fields, each degraded independently with the operators of Section~\ref{subsec:methods_operators} to construct the coarse predictors.

The first is CERRA~\citep{ridalCERRACopernicusEuropean2024}, used in the regional projected-grid experiment at a nominal resolution of \(\Delta x_{\mathrm{HR}} \simeq \SI{5.5}{\kilo\metre}\). A rectangular subdomain is extracted between \(6.05^{\circ}\mathrm{W}\) and \(19.1^{\circ}\mathrm{E}\) and between \(37.0^{\circ}\mathrm{N}\) and \(53.55^{\circ}\mathrm{N}\); the grid columns and rows intersecting these bounds are retained.

The second is ERA5~\citep{hersbachERA5GlobalReanalysis2020,hersbachERA5HourlyData2023}, used in the global experiment on its native regular longitude-latitude grid at \(\Delta x_{\mathrm{HR}} \simeq 0.25^{\circ}\) (about 28 km at the equator).

The GCM-scale field from which the inference predictor is constructed is provided by the HadGEM3-GC3.1-LM climate simulation~\citep{williamsMetOfficeGlobal2018}.
Its native grid is \(1.25^{\circ}\) in latitude by \(1.875^{\circ}\) in longitude, finer than the \(\SI{250}{\kilo\metre}\) target, it is degraded in the same way as the reanalysis fields.

All comparisons between degraded and original fields are performed on the HR grid of each experiment: the CERRA projected Cartesian grid at \(\SI{5.5}{\kilo\metre}\) in the regional experiment, and the native ERA5 \(0.25^{\circ}\) grid in the global experiment. The HadGEM3-GC3.1-LM fields are linearly interpolated onto the corresponding HR grid before degradation, and every degraded field is represented on that same grid (restored to HR dimensions for the non-spectral operators and kept band-limited for the low-pass operator).

Five meteorological variables are considered: surface shortwave radiation (\(R_{\mathrm{SW}}\), W m\(^{-2}\)), 2-m air temperature (\(T_{\mathrm{2m}}\), K), daily precipitation (\(Pr\), mm day\(^{-1}\)), and 10-m wind components (\(U_{10m}\) and \(V_{10m}\), m s\(^{-1}\)). All variables are used at daily resolution: precipitation as daily accumulated totals and the remaining variables as daily means.

The reanalysis data are split as follows: 1986 to 2009 for training, validation from 2010 to 2014, and testing from 2015 to 2024. All reported metrics are computed on the test period (2015--2024). The validation period is used for model selection, retaining for each operator the checkpoint with the lowest validation loss.

Each variable is normalised using its own mean and standard deviation, computed over all grid points and times in the training set. Precipitation is normalised in the same way, without any additional transformation, and the generated precipitation fields are not post-processed (in particular, negative values are not clipped).
\subsection{Experimental framework}\label{subsec:methods_framework}
Let $\xHR$ denote a high-resolution reference field and $\Dop{q}$ a coarse-graining operator associated with method $q$ (Section~\ref{subsec:methods_operators}). The corresponding coarse predictor is defined as
\begin{equation}
\xLR^{(q)} = \Dop{q}\left(\xHR\right),
\label{eq:degradation_generic}
\end{equation}
where all operators are constructed to produce the same nominal coarse resolution within each experiment: $\SI{250}{\kilo\metre}$ on the CERRA grid and \(2.25^{\circ}\) (about 250 km at the equator) on the global ERA5 grid.

Throughout, \emph{degradation} (coarse-graining) denotes the \(\mathrm{HR}\to\mathrm{LR}\) transformation \(\Dop{q}\), while \emph{downscaling} denotes the \(\mathrm{LR}\to\mathrm{HR}\) generative reconstruction. We evaluate the degradation operators in two configurations. In the \emph{training configuration}, we compare the degraded HR reanalysis \(\Dop{q}(\xHR)=\xLR^{(q)}\) with the original HR field \(\xHR\); this measures how much information the operator removes from the field used to train the model. In the \emph{inference configuration}, we compare the degraded GCM field \(\Dop{q}(\mathrm{HadGEM})\) with the GCM field HadGEM; this measures how strongly the operator alters the coarse GCM input used at inference.

The first experiment evaluates the effect of the coarse-graining operator on the predictor itself, by comparing the statistical and spectral characteristics of $\xLR^{(q)}$ for different $q$. The second experiment evaluates the effect of the operator on the downscaling model, by training a separate generative model for each operator and comparing their performance. The third experiment evaluates the sensitivity of a trained model to a change in the coarse-graining operator. In the Cartesian experiment, each model \(M_q\), trained with operator \(\Dop{q}\), is evaluated with predictors \(\xLR^{(q')}\) constructed with every operator \(\Dop{q'}\) in the operator set. This includes the matched case \(q'=q\), which provides the matched baseline, and the mismatched cases \(q'\neq q\). The resulting score matrix quantifies the performance loss when the operator used at inference differs from the one used during training.

For each operator $\Dop{q}$, a conditional generative model (Section~\ref{subsec:methods_model}) is trained using the resulting pairs $(\xLR^{(q)},\xHR)$. Because the models are trained independently, differences in optimisation stochasticity are controlled by fixing the random seed.
\subsection{Coarse-graining operators}\label{subsec:methods_operators}
Three families of coarse-graining operators are considered: spectral low-pass filtering, area averaging, and interpolation.

\begin{itemize}
\item \textbf{Spectral low-pass filtering} removes or attenuates spatial frequencies above the scale that can be represented on the target grid before resolution reduction. On Cartesian grids, the spectral low-pass filtering operator is implemented using a separable Fourier-domain transfer function (Appendix~\ref{app:cartesian_lowpass}). On the spherical grid, an equivalent method is applied in spherical-harmonic space (Appendix~\ref{app:spherical_lowpass}).

\item \textbf{Area averaging} constructs each coarse value from the high-resolution values contributing to the corresponding coarse region. A conservative area averaging, based on cell-overlap weights and average pooling are considered.

\item \textbf{Interpolation} directly resamples the high-resolution field to the target grid using bilinear interpolation, without any pre-filtering; this operator therefore aliases unresolvable scales into the coarse grid (see Appendix~\ref{app:cartesian_interpolation}). It is included because bilinear interpolation is the most common coarse-graining choice in the statistical downscaling literature~\citep{legasaAssessingThreePerfect2023,reyes-elguetaObservationalUncertaintyDeep2026,gonzalez-abadAreDeepLearning2025,bano-medinaSuitabilityDeepConvolutional2021,bano-medinaDownscalingMultimodelClimate2022,rampalHighresolutionDownscalingInterpretable2022,wattGenerativeDiffusionbasedDownscaling2024,duzenliAssessingUtilityStatistical2026} and a standard option of regridding tools such as xESMF~\citep{zhuangPangeodataXESMFV0922025}
\end{itemize}
In regridding practice, the choice is governed primarily by the ratio of source to target grid spacing: bilinear interpolation is appropriate when the field is smooth relative to the target grid spacing or when the target grid is finer than the source, whereas conservative area averaging is preferred when the target grid is coarser, particularly when the ratio is large, because it preserves the area integral and reduces aliasing of unresolved variability~\citep{jonesFirstSecondOrderConservative1999,rajulapatiPerilsRegriddingExamples2021}.

The complete mathematical definitions and implementation details are given in Appendix~A.

The non-spectral methods first construct a reduced-resolution tensor and then bilinearly interpolate it back to the original array dimensions before it is supplied to the model. This second interpolation to the high-resolution grid is a common practice~\citep{rampalHighresolutionDownscalingInterpretable2022,wattGenerativeDiffusionbasedDownscaling2024} as it avoids the architectural gymnastics at the network output to produce the exact target shape, which leads sometimes to deconvolution artefacts~\citep{chengResLapGeneratingHighResolution2020}. The low-pass operators instead return a band-limited field directly on the original array dimensions.

\begin{figure*}[htbp]
    \centering
    \includegraphics[width=\textwidth]{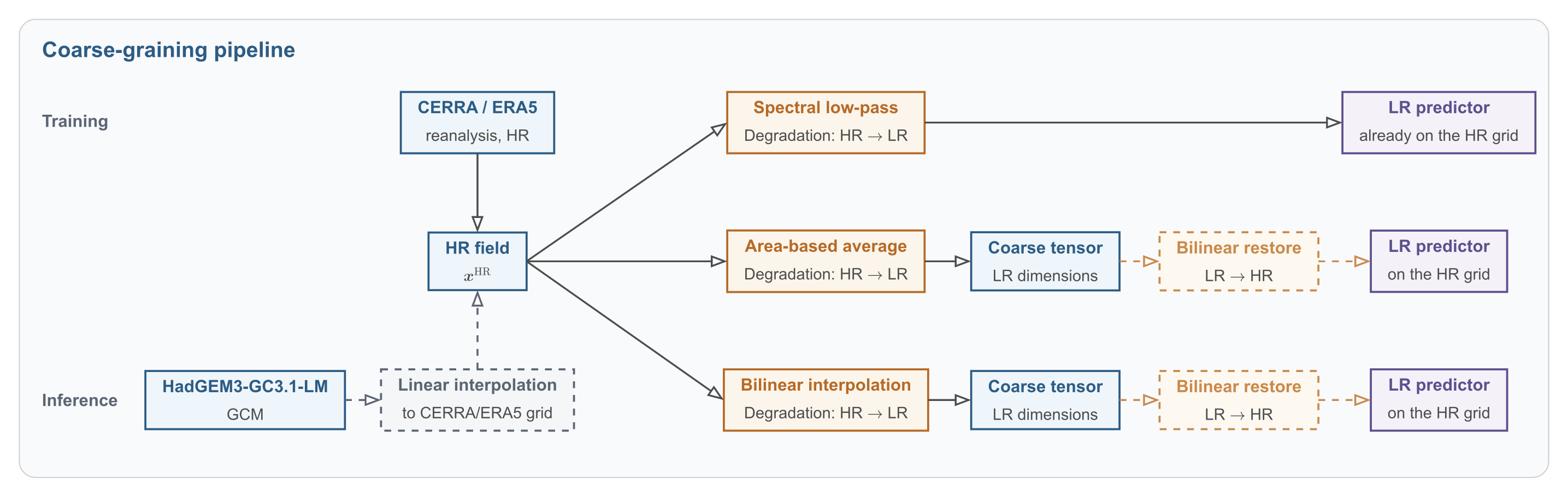}
    \caption{Coarse-graining pipeline. The HR field is taken either from CERRA or ERA5 for training, or from HadGEM3-GC3.1-LM for inference, in the latter case after optional linear interpolation to the CERRA/ERA5 grid. The same operator \(\Dop{q}\) is applied in both configurations: spectral low-pass filtering returns a band-limited predictor directly on the HR grid, whereas area-based averaging and bilinear interpolation first produce a coarse tensor that is bilinearly restored to the HR grid. All operators target the same nominal resolution within each experiment: 250~km for CERRA and \(2.25^{\circ}\) for ERA5.}
    \label{fig:coarse_graining_pipeline}
\end{figure*}

Note that interpolation appears at three distinct stages of the pipeline. First, the LR reference (HadGEM3-GC3.1-LM) is linearly interpolated from its native GCM grid onto the HR grid (CERRA/ERA5) before any degradation. Second, bilinear interpolation is used as a degradation operator to construct the coarse predictor from the HR field (HR$\to$LR); this concerns only the \emph{interpolation} method. Third, the degraded coarse field is bilinearly interpolated back to the HR grid (LR$\to$HR) to match the model input shape; this concerns the non-spectral operators, whose degraded tensors are restored to the original array dimensions. These three uses should not be confused: only the second one is a degradation, while the first is a data preprocessing step and the third an implementation choice. The overall pipeline, including the training and inference configurations, is summarised in Figure~\ref{fig:coarse_graining_pipeline}.
\subsection{Boundary treatment for regional spectral filtering}\label{subsec:methods_padding}

The Fast Fourier Transform (FFT)-based operator requires particular treatment when applied to a limited regional domain. The discrete Fourier transform implicitly represents the input field as periodic, so a mismatch between opposite boundaries can introduce artificial discontinuities and associated spectral leakage and filtering artefacts~\citep{anandFourierContinuationFramework2018}.

To reduce these boundary effects, the regional fields are extended beyond the original domain before applying the Fourier filter. Several extension strategies were tested, including reflection~\citep{aghdasiReductionBoundaryArtifacts1996}, replication, extension using an available surrounding halo, linear periodic extension, and raised-cosine periodic extension (Appendix~\ref{app:cartesian_lowpass}); see~\citep{anandFourierContinuationFramework2018} for a general discussion of Fourier continuation. The comparison is reported in Appendix~\ref{app:cartesian_lowpass}. Among the tested approaches, the raised-cosine periodic extension provided the most satisfactory reduction of boundary artefacts and was therefore adopted for the regional spectral low-pass experiment. The spectral taper width was fixed to $\alpha=0.5$ for both the Cartesian and spherical low-pass filters, based on the sensitivity analyses in Appendix~\ref{app:cartesian_lowpass} and~\ref{app:spherical_lowpass}; the padding width was set to \SI{750}{\kilo\metre} (Appendix~\ref{app:cartesian_lowpass}).
\subsection{Conditional flow-matching model}\label{subsec:methods_model}

A conditional flow-matching model is used to generate high-resolution fields conditioned on the coarse predictor. Flow Matching learns a time-dependent vector field associated with a prescribed probability path connecting a simple, easy-to-sample base distribution, here a standard Gaussian, to the data distribution \citep{lipmanFlowMatchingGenerative2022}.

For each degradation operator $\Dop{q}$, let $\mathbf{x}_1=\xHR$ denote a high-resolution target and let $\mathbf{x}_0\sim\mathcal{N}(\mathbf{0},\mathbf{I})$ denote a sample from the base distribution. We use the linear interpolation path

\begin{equation}
\mathbf{x}_t=(1-t)\mathbf{x}_0+t\mathbf{x}_1,
\qquad
\mathbf{u}_t=\mathbf{x}_1-\mathbf{x}_0,
\label{eq:linear_path}
\end{equation}

where $t\in[0,1]$. The neural vector field is conditioned on the coarse predictor $\xLR^{(q)}$ and trained using the conditional flow-matching objective \citep{tongImprovingGeneralizingFlowbased2023},

\begin{equation}
\mathcal{L}_{\mathrm{FM}}
=
\mathbb{E}
\left[
\left\|
\mathbf{v}_{\theta}\left(
\mathbf{x}_t,t,\xLR^{(q)}
\right)
-
\mathbf{u}_t
\right\|_2^2
\right].
\label{eq:fm_loss}
\end{equation}

The vector field is parameterised by a diffusion-style conditional U-Net \citep{ronnebergerUNetConvolutionalNetworks2015,dhariwalDiffusionModelsBeat2021}. The flow time $t$ is represented using a sinusoidal embedding~\citep{hoDenoisingDiffusionProbabilistic2020} followed by a multilayer perceptron. Calendar-time information is encoded separately, and the two embeddings are concatenated to form the conditioning representation. This representation modulates the residual blocks through learned scale-and-shift parameters applied after GroupNorm, following the conditioning strategy used in diffusion U-Nets \citep{dhariwalDiffusionModelsBeat2021}. The intermediate state $\mathbf{x}_t$ and the coarse predictor $\xLR^{(q)}$ are concatenated along the channel dimension at the network input. Static orography and land-sea mask fields are incorporated in the same manner.

Training uses the AdamW optimizer \citep{loshchilovDecoupledWeightDecay2018}. The main architectural and training hyperparameters are summarised in Table~\ref{tab:fm_hyperparameters}.

\begin{table}[ht]
\centering
\small
\begin{tabular}{ll}
\toprule
Hyperparameter & Value \\
\midrule
Embedding dimension & 256 \\
Base channels & 32 \\
Channel multipliers & [1, 2, 4, 8] \\
Residual blocks per stage & 2 \\
Self-attention & Bottleneck only \\
\midrule
Optimizer & AdamW \\
Weight decay & 0 \\
Learning rate schedule & $10^{-3}$ to $10^{-6}$ \\
Batch size & 64 \\
\bottomrule
\end{tabular}
\caption{Main architectural and training hyperparameters of the conditional flow-matching model.}
\label{tab:fm_hyperparameters}
\end{table}

During inference, the learned vector field is integrated from $t=0$ to $t=1$ using 50 euler flow-matching sampling steps.
\subsection{Evaluation}\label{subsec:methods_metrics}
The downscaling performance is evaluated using the following metrics, where $\mathbf{y}$ denotes the reference field and $\hat{\mathbf{y}}$ the predicted field:
\begin{itemize}
\item Mean bias measures the signed difference:
\[
    \mathrm{Bias} = \mathbb{E}\left[\hat{\mathbf{y}}-\mathbf{y}\right],
\]
\item Root-mean-square error (RMSE) measures the expected magnitude of the error:
\[
    \mathrm{RMSE} = \sqrt{\mathbb{E}\left[(\hat{\mathbf{y}}-\mathbf{y})^2\right]},
\]
where the expectation is estimated by averaging over the grid points and days of the test period.
\item Anomaly correlation coefficient (ACC) Pearson correlation between anomalies with
respect to a climatological reference $\bar{\mathbf{y}}_{\mathrm{clim}}(t)$ that varies with
day-of-year:
\[
\mathrm{ACC} = \frac{\mathrm{Cov}[\mathbf{y}-\bar{\mathbf{y}}_{\mathrm{clim}},\,\hat{\mathbf{y}}-\bar{\mathbf{y}}_{\mathrm{clim}}]}
{\sqrt{\mathrm{Var}[\mathbf{y}-\bar{\mathbf{y}}_{\mathrm{clim}}]\,\mathrm{Var}[\hat{\mathbf{y}}-\bar{\mathbf{y}}_{\mathrm{clim}}]}}.
\]
The climatology $\bar{\mathbf{y}}_{\mathrm{clim}}(t)$ is computed as the day-of-year mean of the reference field over the test period, and the ACC is evaluated per grid point over time.
\item Ratio of variances (RoV) measures whether the field \(\hat{\mathbf{y}}\) is over- or under-dispersed with respect to the reference \(\mathbf{y}\):
\[
    \mathrm{RoV} = \frac{\mathrm{Var}[\hat{\mathbf{y}}]}{\mathrm{Var}[\mathbf{y}]},
\]
where both variances are temporal variances of the anomalies with respect to the day-of-year climatology, computed at each grid point and then averaged over the domain.
\item Power spectrum density (PSD) measures the per-wavenumber energy content.
\end{itemize}

All metrics are computed on the test period (2015--2024). Due to the stochastic nature of the downscaling model, we generate 10 ensemble members per input field and compute the scores on the ensemble mean.
\section{Results}\label{sec:results}
This section examines how the definition of the low-resolution predictor affects statistical downscaling under two grid geometries: a Cartesian, projected-grid treatment of CERRA and a spherical treatment of ERA5 on its native global longitude-latitude grid. The two geometries bound the geometric complexity relevant to coarse-graining: the former provides a setting in which physical distance, grid spacing and Fourier wavenumbers coincide, isolating the effect of the degradation operator itself; the latter introduces genuine spherical geometry, in which the physical distance associated with a longitude increment decreases with latitude and grid-cell area is proportional to the difference in the sine of the latitude edges.

The remainder of this section is organised as follows. Section~\ref{subsec:direct_effect} compares the degraded predictors directly, for the Cartesian CERRA experiment and the global spherical ERA5 experiment. Section~\ref{subsec:downscaling} examines how these predictor-level differences propagate to the learned downscaling model. Section~\ref{subsec:era5_lambert} discuss the case of regional ERA5, where the native grid is not compatible with the FFT. Section~\ref{subsec:synthesis} synthesises the results.
\subsection{Direct effect of the degradation operator}\label{subsec:direct_effect}
Before training any downscaling model, the degraded predictors from each experiment are compared directly against their respective reference fields.

\begin{table*}[t]
\centering
\small
\setlength{\tabcolsep}{3pt}
\renewcommand{\arraystretch}{1.05}
\begin{tabular}{@{}l*{10}{c}@{}}
\toprule
\textbf{Method} & \multicolumn{2}{c}{\textbf{$R_{\mathrm{SW}}$}} & \multicolumn{2}{c}{\textbf{$T_{2m}$}} & \multicolumn{2}{c}{\textbf{$Pr$}} & \multicolumn{2}{c}{\textbf{$U_{10m}$}} & \multicolumn{2}{c}{\textbf{$V_{10m}$}} \\
\cline{2-3} \cline{4-5} \cline{6-7} \cline{8-9} \cline{10-11}
 & \textbf{CERRA} & \textbf{GCM} & \textbf{CERRA} & \textbf{GCM} & \textbf{CERRA} & \textbf{GCM} & \textbf{CERRA} & \textbf{GCM} & \textbf{CERRA} & \textbf{GCM} \\
\hline
\multicolumn{11}{@{}l@{}}{\textbf{Bias $\rightarrow 0$}} \\[-2pt]
Low-pass & \textit{-0.016} & \textit{0.003} & \textit{0.005} & \textit{0.001} & \textit{-0.001} & \textit{0.0} & \textit{0.0} & \textit{-0.001} & \textit{0.001} & \textit{0.0} \\
Conservative average & \textbf{0.0} & \textbf{0.0} & \textbf{0.0} & \textbf{0.0} & \textbf{0.0} & \textbf{0.0} & \textbf{0.0} & \textbf{0.0} & \textbf{0.0} & \textbf{0.0} \\
Interpolate & -0.062 & -0.015 & -0.152 & 0.014 & 0.025 & 0.008 & -0.030 & 0.013 & 0.032 & -0.002 \\
Average Pooling & -2.156 & -2.377 & -0.176 & -0.179 & 0.056 & 0.060 & 0.031 & 0.033 & 0.047 & 0.027 \\
\hline
\multicolumn{11}{@{}l@{}}{\textbf{RMSE $\downarrow$}} \\[-2pt]
Low-pass & \textbf{15.767} & \textbf{6.853} & \textbf{1.590} & \textbf{0.349} & \textbf{2.851} & \textbf{0.966} & \textbf{1.070} & \textbf{0.362} & \textbf{1.028} & \textbf{0.355} \\
Conservative average & \textit{20.244} & 11.864 & \textit{1.858} & 0.763 & \textit{3.286} & 1.583 & \textit{1.333} & 0.722 & \textit{1.314} & 0.722 \\
Interpolate & 21.385 & \textit{11.240} & 2.059 & \textit{0.691} & 3.622 & \textit{1.511} & 1.422 & \textit{0.669} & 1.406 & \textit{0.677} \\
Average Pooling & 22.838 & 14.801 & 2.038 & 1.066 & 3.483 & 1.854 & 1.451 & 0.868 & 1.440 & 0.899 \\
\hline
\multicolumn{11}{@{}l@{}}{\textbf{ACC $\uparrow$}} \\[-2pt]
Low-pass & \textbf{0.948} & \textbf{0.983} & \textbf{0.967} & \textbf{0.995} & \textbf{0.884} & \textbf{0.970} & \textbf{0.935} & \textbf{0.993} & \textbf{0.935} & \textbf{0.993} \\
Conservative average & \textit{0.913} & 0.954 & \textit{0.951} & 0.984 & \textit{0.837} & \textit{0.926} & \textit{0.916} & 0.978 & \textit{0.915} & 0.979 \\
Interpolate & 0.898 & \textit{0.956} & 0.942 & \textit{0.986} & 0.792 & 0.926 & 0.905 & \textit{0.981} & 0.901 & \textit{0.982} \\
Average Pooling & 0.882 & 0.924 & 0.941 & 0.974 & 0.801 & 0.886 & 0.905 & 0.965 & 0.897 & 0.958 \\
\hline
\multicolumn{11}{@{}l@{}}{\textbf{RoV $\rightarrow 1$}} \\[-2pt]
Low-pass & \textbf{0.965} & \textbf{0.991} & \textbf{0.991} & \textbf{0.998} & \textbf{0.795} & \textbf{0.907} & \textbf{0.945} & \textbf{0.988} & \textbf{0.945} & \textbf{0.990} \\
Conservative average & 0.906 & 0.958 & 0.983 & \textit{0.993} & 0.601 & 0.680 & 0.840 & 0.908 & 0.843 & 0.902 \\
Interpolate & \textit{0.940} & \textit{0.973} & \textit{0.985} & 0.992 & \textit{0.748} & \textit{0.779} & \textit{0.907} & \textit{0.951} & \textit{0.900} & \textit{0.935} \\
Average Pooling & 0.910 & 0.958 & 0.959 & 0.964 & 0.615 & 0.697 & 0.876 & 0.919 & 0.892 & 0.934 \\
\bottomrule
\end{tabular}
\caption{CERRA regional (Cartesian) experiment: bias, RMSE, ACC and RoV of the degraded predictors against the two references. Each variable has two columns: \texttt{CERRA} compares $\hat{\mathbf{y}}=\Dop{q}(\mathrm{CERRA})$ with $\mathbf{y}=\mathrm{CERRA}$ (training configuration); \texttt{GCM} compares $\hat{\mathbf{y}}=\Dop{q}(\mathrm{HadGEM})$ with $\mathbf{y}$ the HadGEM3-GC3.1-LM field interpolated onto the CERRA grid (inference configuration).}
\label{tab:cerra_stats_bias_rmse_acc_rov}

\par\footnotesize Best and second-best values are shown in bold and italic, respectively. Units: $R_{\mathrm{SW}}$ in W\,m$^{-2}$, $T_{2m}$ in K, $Pr$ in mm\,day$^{-1}$, and wind components in m\,s$^{-1}$.
\end{table*}
\begin{table*}[t]
\centering
\small
\setlength{\tabcolsep}{3pt}
\renewcommand{\arraystretch}{1.05}
\begin{tabular}{@{}l*{10}{c}@{}}
\toprule
\textbf{Method} & \multicolumn{2}{c}{\textbf{$R_{\mathrm{SW}}$}} & \multicolumn{2}{c}{\textbf{$T_{2m}$}} & \multicolumn{2}{c}{\textbf{$Pr$}} & \multicolumn{2}{c}{\textbf{$U_{10m}$}} & \multicolumn{2}{c}{\textbf{$V_{10m}$}} \\
\cline{2-3} \cline{4-5} \cline{6-7} \cline{8-9} \cline{10-11}
 & \textbf{ERA5} & \textbf{GCM} & \textbf{ERA5} & \textbf{GCM} & \textbf{ERA5} & \textbf{GCM} & \textbf{ERA5} & \textbf{GCM} & \textbf{ERA5} & \textbf{GCM} \\
\hline
\multicolumn{11}{@{}l@{}}{\textbf{Bias $\rightarrow 0$}} \\[-2pt]
Spherical low-pass & \textbf{0.001} & \textbf{0.001} & \textbf{-0.003} & \textit{-0.004} & \textbf{0.0} & \textbf{0.0} & \textit{-0.005} & \textit{-0.001} & \textit{0.003} & \textit{0.0} \\
Interpolate & \textit{-0.036} & \textit{-0.012} & \textit{0.004} & \textbf{-0.001} & \textit{0.0} & \textit{0.001} & -0.006 & 0.002 & -0.005 & -0.001 \\
Average Pooling & 0.049 & 0.051 & 0.071 & 0.072 & 0.003 & 0.003 & \textbf{-0.002} & \textbf{0.0} & \textbf{0.0} & \textbf{0.0} \\
\hline
\multicolumn{11}{@{}l@{}}{\textbf{RMSE $\downarrow$}} \\[-2pt]
Spherical low-pass & \textbf{11.214} & \textbf{7.536} & \textbf{1.043} & \textbf{0.612} & \textbf{2.770} & \textbf{1.539} & \textbf{0.791} & \textit{0.506} & \textbf{0.740} & 0.517 \\
Interpolate & \textit{12.814} & \textit{8.815} & \textit{1.141} & \textit{0.641} & 3.218 & \textit{1.923} & \textit{0.847} & \textbf{0.459} & \textit{0.753} & \textbf{0.418} \\
Average Pooling & 13.123 & 9.636 & 1.148 & 0.780 & 3.067 & 2.072 & 0.866 & 0.555 & 0.761 & 0.495 \\
\hline
\multicolumn{11}{@{}l@{}}{\textbf{ACC $\uparrow$}} \\[-2pt]
Spherical low-pass & \textbf{0.959} & \textbf{0.976} & \textbf{0.983} & \textbf{0.994} & \textbf{0.912} & \textbf{0.964} & \textbf{0.968} & \textit{0.987} & \textbf{0.970} & \textit{0.986} \\
Interpolate & 0.947 & \textit{0.971} & 0.978 & \textit{0.992} & 0.886 & \textit{0.956} & 0.965 & \textbf{0.989} & 0.967 & \textbf{0.988} \\
Average Pooling & \textit{0.948} & 0.969 & \textit{0.978} & 0.990 & \textit{0.900} & 0.951 & 0.965 & 0.985 & 0.967 & 0.986 \\
\hline
\multicolumn{11}{@{}l@{}}{\textbf{RoV $\rightarrow 1$}} \\[-2pt]
Spherical low-pass & \textbf{0.970} & \textbf{0.988} & \textbf{0.992} & \textbf{0.998} & \textbf{0.831} & \textbf{0.910} & \textbf{0.988} & \textbf{0.993} & \textbf{0.987} & \textbf{0.993} \\
Interpolate & \textit{0.955} & \textit{0.971} & \textit{0.985} & \textit{0.990} & \textit{0.797} & \textit{0.836} & \textit{0.942} & \textit{0.947} & \textit{0.953} & \textit{0.955} \\
Average Pooling & 0.933 & 0.956 & 0.975 & 0.983 & 0.703 & 0.766 & 0.912 & 0.922 & 0.928 & 0.932 \\
\bottomrule
\end{tabular}
\caption{ERA5 global (spherical) experiment: bias, RMSE, ACC and RoV of the degraded predictors against the two references. Each variable has two columns: \texttt{ERA5} compares $\hat{\mathbf{y}}=\Dop{q}(\mathrm{ERA5})$ with $\mathbf{y}=\mathrm{ERA5}$ (training configuration); \texttt{GCM} compares $\hat{\mathbf{y}}=\Dop{q}(\mathrm{HadGEM})$ with $\mathbf{y}$ the HadGEM3-GC3.1-LM field interpolated onto the ERA5 grid (inference configuration).}
\label{tab:era5_sphere_stats_bias_rmse_acc_rov}

\par\footnotesize Best and second-best values are shown in bold and italic, respectively. Units: $R_{\mathrm{SW}}$ in W\,m$^{-2}$, $T_{2m}$ in K, $Pr$ in mm\,day$^{-1}$, and wind components in m\,s$^{-1}$.
\end{table*}

Tables~\ref{tab:cerra_stats_bias_rmse_acc_rov} and~\ref{tab:era5_sphere_stats_bias_rmse_acc_rov} report bias, RMSE, ACC, and RoV for every operator in each experiment. Average pooling is the weakest of the tested operators in the regional experiment, this is expected as in the case of a non-integer downscaling factor, the average pooling operator misses some points at the borders of the high-resolution field.

Among the remaining ones, the spectral operators show the best RMSE, ACC and RoV in essentially every combination of variable and reference, with conservative area averaging and bilinear interpolation fighting for the second place. The gap between operators is itself variable-dependent: precipitation and surface shortwave radiation in particular, are less smooth and more intermittent, and show much larger spread between operators and are systematically harder to reproduce at coarse resolution. The ratio of variances (Figures~\ref{fig:cerra_variance_ratio} and~\ref{fig:era5_variance_ratio}, Appendix~B) confirms this: precipitation and surface shortwave radiation lose substantially more variance under degradation than the smoother wind fields.

For both degradation experiments, when the degraded fields are verified against the LR reference (HadGEM3-GC3.1-LM interpolated onto the CERRA/ERA5 grids), i.e. when comparing \(\Dop{q}(\mathrm{HadGEM})\) with HadGEM, RMSE and bias are, as expected, substantially smaller than when verified against the HR reanalysis (\(\Dop{q}(\mathrm{CERRA})\) vs CERRA, resp. \(\Dop{q}(\mathrm{ERA5})\) vs ERA5) for every operator and variable. At inference time, the predictor used for downscaling is a coarse-resolution field, this comparison therefore allows spotting more large-scale bias, which makes it arguably more relevant for our study. 
\begin{figure*}[htbp]
    \centering
    \includegraphics[width=\textwidth]{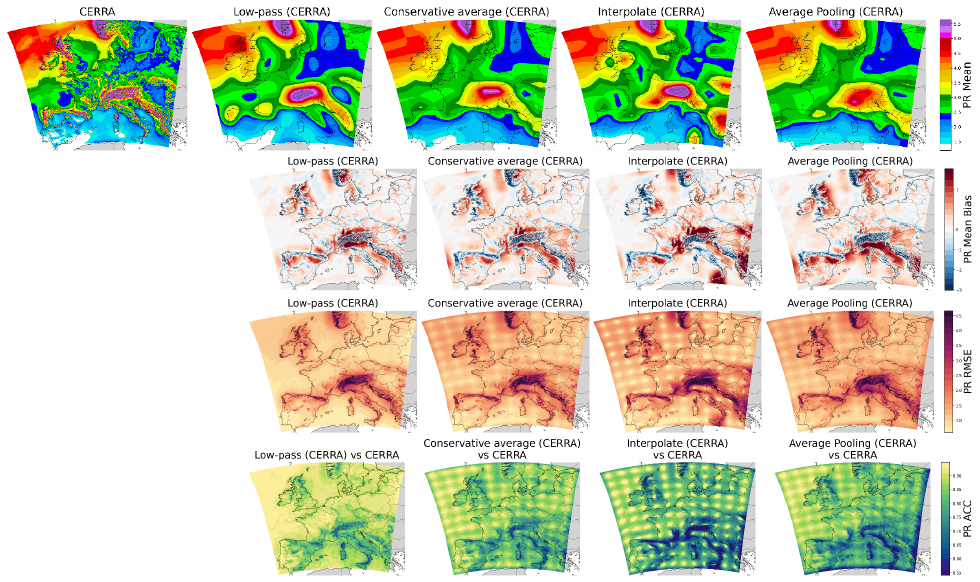}
    \caption{Training configuration (CERRA vs degraded CERRA): Precipitation mean, bias, RMSE and ACC for low-pass filtering, conservative area averaging, and bilinear interpolation.}\label{fig:cartesian_degradation}
\end{figure*}
\begin{figure*}[htbp]
    \centering
    \includegraphics[width=\textwidth]{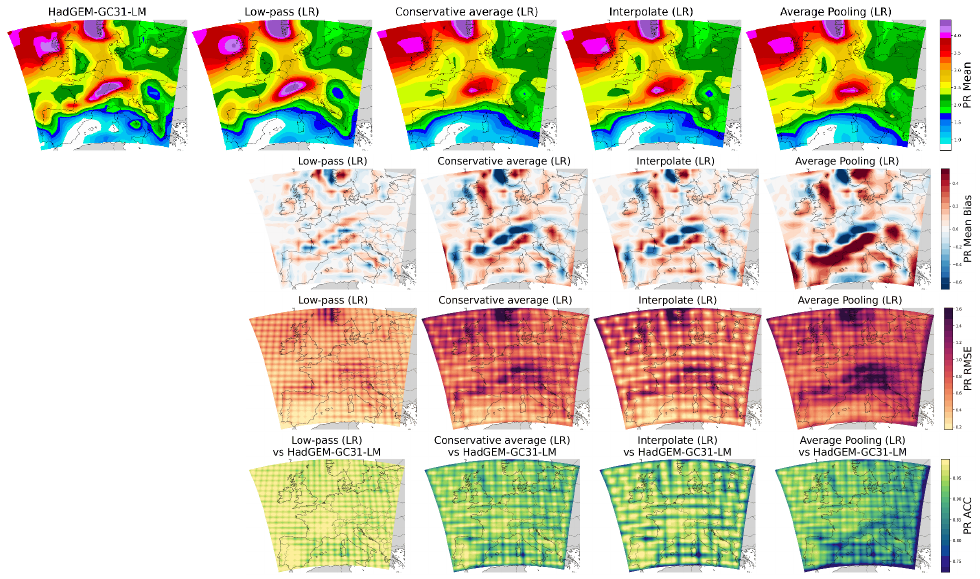}
    \caption{Inference configuration (HadGEM3-GC3.1-LM vs degraded HadGEM3-GC3.1-LM): Precipitation mean, bias, RMSE and ACC for low-pass filtering, conservative area averaging, and bilinear interpolation.}\label{fig:cartesian_degradation_lr}
\end{figure*}

Spatially, on the training configuration (see figure~\ref{fig:cartesian_degradation}, see also Appendix figure~\ref{fig:era5_degradation}), non-spectral methods introduce a distinctive chequerboard pattern in the RMSE and ACC fields; this pattern is the grid-scale signature of the aliasing produced by the non-filtered resampling, and for both operators it traces the underlying coarse grid after the bilinear restoration step, a signature also reported and attributed to the bilinear degradation interpolation in \citep{shaDeepLearningBasedGriddedDownscaling2020}. They are less pronounced in wind fields, which are smoother, and almost absent in temperature maps (see Fig.~\ref{fig:cerra_bias_infer}). This variable dependence is visible in the RMSE maps for all variables (Figures~\ref{fig:cerra_rmse_train} and~\ref{fig:era5_rmse_train}, Appendix~B), where the chequerboard signature is clearly weaker for $U_{10m}$ and $V_{10m}$ than for $Pr$ and $R_{\mathrm{SW}}$. On bias maps, depending on the variable, the difference between maps is more subtle, but overall the low-pass operator produces slightly less spatial bias.

On the inference configuration, Figures~\ref{fig:cartesian_degradation_lr} and \ref{fig:era5_degradation_lr}, the bias scale is substantially lower than on the training configuration as there are less high-resolution details to be lost in the degradation process. However, the difference between the operators is more pronounced in favour of the low-pass operator as expected, since the low-pass operator is designed to remove only high-frequency while the other two operators change the dimensionality of the field and introduce additional errors.

\begin{figure*}
    \centering
    \includegraphics[width=\textwidth]{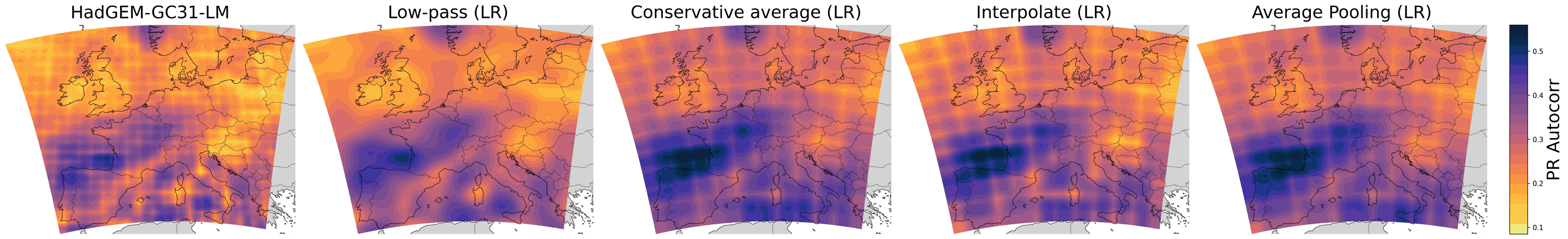}
    \caption{Inference configuration (HadGEM3-GC3.1-LM vs degraded HadGEM3-GC3.1-LM): Lag-1 temporal autocorrelation of daily precipitation, computed at each grid cell as the Pearson correlation between the time series $x_t$ and $x_{t+1}$ over the evaluation period, for the three degradation methods: low-pass filtering, conservative area averaging, and bilinear interpolation.}\label{fig:cartesian_degradation_lr_autocorr}
\end{figure*}
A chequerboard pattern is also visible in the low-pass ACC and RMSE maps of the inference configuration. It does not come from the degraded field: the autocorrelation maps (Figure~\ref{fig:cartesian_degradation_lr_autocorr}) confirm that the low-pass filter removes the grid-scale artefact created when the HadGEM3-GC3.1-LM field was first interpolated to the CERRA/ERA5 grids~\citep{hessFastScaleadaptiveUncertaintyaware2025}. The artefact is still present in the reference field (the interpolated, unfiltered HadGEM3-GC3.1-LM field), so it appears in the score maps as part of the difference between the filtered degraded field and this reference. For the interpolation and area-averaging operators, the pattern has two sources: the same reference artefact, and an additional grid-scale pattern introduced in the degraded field by the bilinear restoration step. The inference-configuration RMSE maps for all variables are shown in Figures~\ref{fig:cerra_rmse_infer} and~\ref{fig:era5_rmse_infer} (Appendix~B).
\begin{figure*}[htbp]
    \centering
    \includegraphics[width=\textwidth]{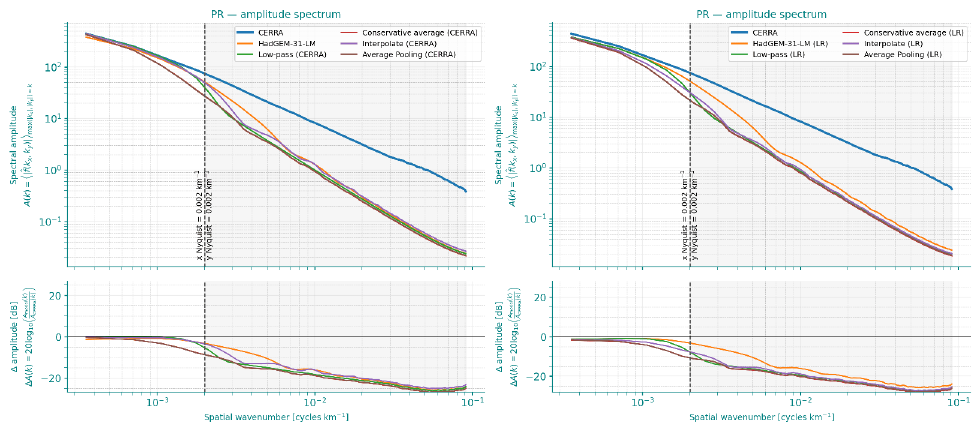}
    \caption{Effect of degradation operators on the precipitation amplitude spectrum. Left: training configuration (CERRA vs degraded CERRA). Right: inference configuration (HadGEM3-GC3.1-LM vs degraded HadGEM3-GC3.1-LM).}\label{fig:cartesian_degradation_spectrum}
\end{figure*}

Figure~\ref{fig:cartesian_degradation_spectrum} shows that the low-pass operator preserves the spectral content of the original field up to the cutoff frequency, while the other two operators start losing amplitude at lower frequencies, all operators have similar spectral content beyond the cutoff frequency. 
Finally, The low-pass operator is therefore the most faithful to the original field, however, these results need to be validated on the downscaled fields to see if the same ranking holds on them.
\subsection{Impact on learned downscaling}\label{subsec:downscaling}
\begin{figure*}[htbp]
    \centering
    \includegraphics[width=\textwidth]{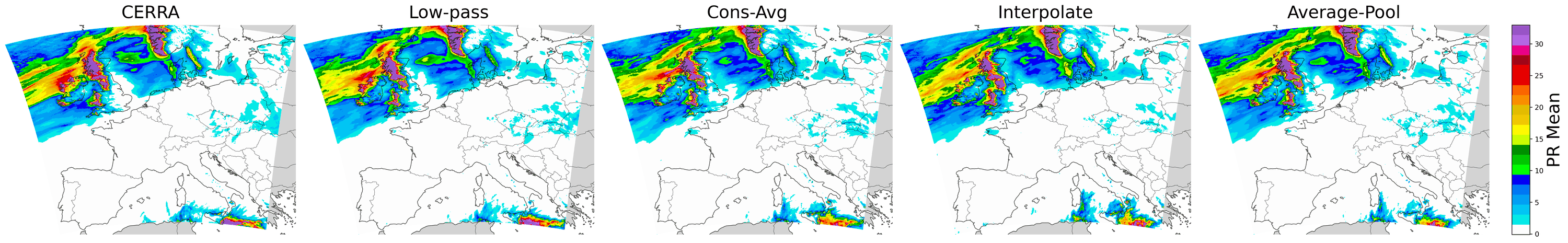}
    \caption{Example of downscaled precipitation fields for the degradation operators (01-01-2015).}\label{fig:cartesian_example}
\end{figure*}

Following the protocol of Section~\ref{subsec:methods_model}, a flow-matching model is trained to predict all five target variables once given their degraded counterparts, per each of the degradation operators. Figure~\ref{fig:cartesian_example} shows an example of the downscaled precipitation fields for the operators, there is no significant difference between the operators on this sample.
\begin{figure*}[htbp]
    \centering
    \includegraphics[width=\textwidth]{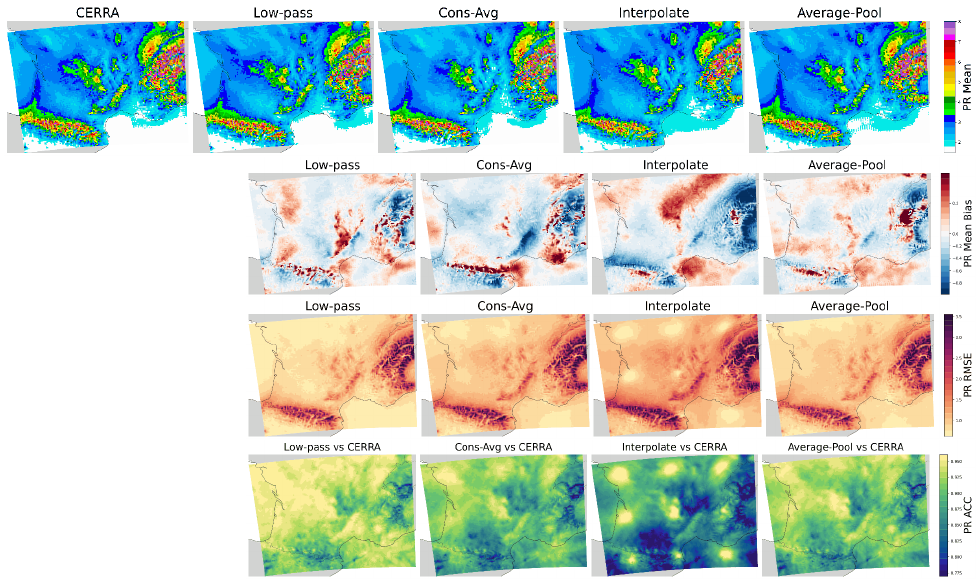}
    \caption{Downscaling configuration (CERRA vs predicted precipitation fields, ensemble mean, 2015--2024): Mean, bias, RMSE and ACC for low-pass filtering, conservative area averaging, and bilinear interpolation.}\label{fig:cartesian_predictions}
\end{figure*}
\begin{table*}[htbp]
\centering
\small
\setlength{\tabcolsep}{4pt}
\renewcommand{\arraystretch}{1.05}
\begin{tabular}{@{}ll*{5}{c}@{}}
\toprule
 & \textbf{Method} & \textbf{$R_{\mathrm{SW}}$} & \textbf{$T_{2m}$} & \textbf{$Pr$} & \textbf{$U_{10m}$} & \textbf{$V_{10m}$} \\
\hline
\multirow{4}{*}{\rotatebox{90}{\textbf{Bias $\rightarrow 0$}}} & Low-pass & $0.380 \pm 0.059$ & $-0.003 \pm 0.004$ & $-0.036 \pm 0.006$ & $\mathit{0.012 \pm 0.002}$ & $-0.059 \pm 0.002$ \\
 & Cons-Avg & $-0.380 \pm 0.042$ & $-0.007 \pm 0.004$ & $-0.048 \pm 0.005$ & $-0.034 \pm 0.001$ & $-0.092 \pm 0.002$ \\
 & Interpolate & $0.595 \pm 0.069$ & $0.052 \pm 0.006$ & $\mathit{0.020 \pm 0.008}$ & $\boldsymbol{0.009 \pm 0.002}$ & $-0.067 \pm 0.003$ \\
 & Average-Pool & $0.483 \pm 0.033$ & $0.012 \pm 0.002$ & $\boldsymbol{0.017 \pm 0.003}$ & $0.061 \pm 0.001$ & $-0.022 \pm 0.001$ \\
\hline
\multirow{4}{*}{\rotatebox{90}{\textbf{RMSE $\downarrow$}}} & Low-pass & $\boldsymbol{12.166 \pm 0.732}$ & $\boldsymbol{0.521 \pm 0.009}$ & $\boldsymbol{1.938 \pm 0.060}$ & $\boldsymbol{0.454 \pm 0.004}$ & $\boldsymbol{0.450 \pm 0.004}$ \\
 & Cons-Avg & $15.212 \pm 0.952$ & $0.635 \pm 0.008$ & $2.319 \pm 0.069$ & $\mathit{0.555 \pm 0.006}$ & $0.549 \pm 0.004$ \\
 & Interpolate & $17.646 \pm 1.129$ & $0.652 \pm 0.010$ & $2.662 \pm 0.076$ & $0.637 \pm 0.006$ & $0.625 \pm 0.005$ \\
 & Average-Pool & $\mathit{15.039 \pm 0.945}$ & $\mathit{0.589 \pm 0.009}$ & $\mathit{2.269 \pm 0.066}$ & $0.560 \pm 0.005$ & $\mathit{0.531 \pm 0.004}$ \\
\hline
\multirow{4}{*}{\rotatebox{90}{\textbf{ACC $\uparrow$}}} & Low-pass & $\boldsymbol{0.966 \pm 0.001}$ & $\boldsymbol{0.981 \pm 0.001}$ & $\boldsymbol{0.936 \pm 0.003}$ & $\boldsymbol{0.979 \pm 0.001}$ & $\boldsymbol{0.978 \pm 0.001}$ \\
 & Cons-Avg & $\mathit{0.946 \pm 0.002}$ & $0.964 \pm 0.002$ & $0.903 \pm 0.004$ & $0.973 \pm 0.001$ & $0.972 \pm 0.001$ \\
 & Interpolate & $0.924 \pm 0.002$ & $0.968 \pm 0.002$ & $0.868 \pm 0.005$ & $0.968 \pm 0.001$ & $0.966 \pm 0.002$ \\
 & Average-Pool & $0.944 \pm 0.001$ & $\mathit{0.973 \pm 0.002}$ & $\mathit{0.904 \pm 0.004}$ & $\mathit{0.974 \pm 0.001}$ & $\mathit{0.972 \pm 0.001}$ \\
\hline
\multirow{4}{*}{\rotatebox{90}{\textbf{RoV $\rightarrow 1$}}} & Low-pass & $0.932 \pm 0.002$ & $0.974 \pm 0.002$ & $0.857 \pm 0.004$ & $0.990 \pm 0.001$ & $0.975 \pm 0.002$ \\
 & Cons-Avg & $0.938 \pm 0.003$ & $0.969 \pm 0.006$ & $0.828 \pm 0.004$ & $0.985 \pm 0.001$ & $0.993 \pm 0.002$ \\
 & Interpolate & $0.890 \pm 0.004$ & $0.941 \pm 0.003$ & $0.800 \pm 0.009$ & $0.966 \pm 0.002$ & $0.962 \pm 0.003$ \\
 & Average-Pool & $0.924 \pm 0.002$ & $0.961 \pm 0.003$ & $0.862 \pm 0.006$ & $0.975 \pm 0.001$ & $0.978 \pm 0.001$ \\
\bottomrule
\end{tabular}
\caption{Ensemble mean downscaling performance of the different coarse-graining operators, evaluated on the CERRA regional experiment. Values are reported with their 95\% confidence interval ($\pm$ half-width). Bold and italic values indicate the best and second-best values, respectively, within each variable and metric.}
\label{tab:pred_scores}

\par\footnotesize Units: $R_{\mathrm{SW}}$ in W\,m$^{-2}$, $T_{2m}$ in K, $Pr$ in mm\,day$^{-1}$, and wind components in m\,s$^{-1}$.
\end{table*}

Table~\ref{tab:pred_scores} reports the downscaling performance. In general, there is less difference between the operators than in the direct comparison, even though the low-pass operator still gives the overall best performance, and bilinear interpolation yields the highest RMSE (worst performance). Figure~\ref{fig:cartesian_predictions} shows that chequerboard patterns are still visible in the RMSE and ACC maps more clearly for the bilinear interpolation than for the conservative area averaging, a variable dependence that is confirmed for all five variables in the ensemble-mean RMSE and ACC maps of Appendix~\ref{app:pred_figures} (Figures~\ref{fig:pred_rmse_all} and~\ref{fig:pred_acc_all}). This is consistent with the expectation that the model may learn to compensate some of the degradation operator's effect, but not all of it.

\begin{table*}
\centering
\small
\setlength{\tabcolsep}{3pt}
\begin{tabular}{@{}l*{15}{c}@{}}
\toprule
 & \multicolumn{3}{c}{$R_{\mathrm{SW}}$} & \multicolumn{3}{c}{$T_{2m}$} & \multicolumn{3}{c}{$Pr$} & \multicolumn{3}{c}{$U_{10m}$} & \multicolumn{3}{c}{$V_{10m}$} \\
\cline{2-4}
\cline{5-7}
\cline{8-10}
\cline{11-13}
\cline{14-16}
\textbf{Test} & LP & Avg & Int & LP & Avg & Int & LP & Avg & Int & LP & Avg & Int & LP & Avg & Int \\
\midrule
Train: LP & \shortstack{\textbf{15.3} \\ {\tiny $\pm$ 0.9}} & \shortstack{24.4 \\ {\tiny $\pm$ 1.8}} & \shortstack{27.2 \\ {\tiny $\pm$ 1.9}} & \shortstack{\textbf{0.65} \\ {\tiny $\pm$ 0.01}} & \shortstack{1.12 \\ {\tiny $\pm$ 0.02}} & \shortstack{1.60 \\ {\tiny $\pm$ 0.02}} & \shortstack{\textbf{2.43} \\ {\tiny $\pm$ 0.07}} & \shortstack{3.83 \\ {\tiny $\pm$ 0.11}} & \shortstack{4.84 \\ {\tiny $\pm$ 0.12}} & \shortstack{\textbf{0.58} \\ {\tiny $\pm$ 0.00}} & \shortstack{1.16 \\ {\tiny $\pm$ 0.01}} & \shortstack{1.43 \\ {\tiny $\pm$ 0.02}} & \shortstack{\textbf{0.58} \\ {\tiny $\pm$ 0.00}} & \shortstack{1.17 \\ {\tiny $\pm$ 0.01}} & \shortstack{1.45 \\ {\tiny $\pm$ 0.02}} \\
Train: Avg & \shortstack{21.7 \\ {\tiny $\pm$ 1.4}} & \shortstack{\textbf{19.8} \\ {\tiny $\pm$ 1.2}} & \shortstack{26.1 \\ {\tiny $\pm$ 1.7}} & \shortstack{1.10 \\ {\tiny $\pm$ 0.02}} & \shortstack{\textbf{0.79} \\ {\tiny $\pm$ 0.01}} & \shortstack{1.49 \\ {\tiny $\pm$ 0.02}} & \shortstack{3.37 \\ {\tiny $\pm$ 0.09}} & \shortstack{\textbf{2.96} \\ {\tiny $\pm$ 0.08}} & \shortstack{4.52 \\ {\tiny $\pm$ 0.12}} & \shortstack{1.03 \\ {\tiny $\pm$ 0.01}} & \shortstack{\textbf{0.71} \\ {\tiny $\pm$ 0.01}} & \shortstack{1.31 \\ {\tiny $\pm$ 0.02}} & \shortstack{1.11 \\ {\tiny $\pm$ 0.01}} & \shortstack{\textbf{0.71} \\ {\tiny $\pm$ 0.01}} & \shortstack{1.36 \\ {\tiny $\pm$ 0.02}} \\
Train: Int & \shortstack{21.0 \\ {\tiny $\pm$ 1.3}} & \shortstack{22.7 \\ {\tiny $\pm$ 1.4}} & \shortstack{\textbf{22.4} \\ {\tiny $\pm$ 1.4}} & \shortstack{1.16 \\ {\tiny $\pm$ 0.01}} & \shortstack{1.21 \\ {\tiny $\pm$ 0.01}} & \shortstack{\textbf{0.81} \\ {\tiny $\pm$ 0.01}} & \shortstack{3.37 \\ {\tiny $\pm$ 0.09}} & \shortstack{3.40 \\ {\tiny $\pm$ 0.09}} & \shortstack{\textbf{3.32} \\ {\tiny $\pm$ 0.09}} & \shortstack{0.97 \\ {\tiny $\pm$ 0.01}} & \shortstack{0.97 \\ {\tiny $\pm$ 0.01}} & \shortstack{\textbf{0.81} \\ {\tiny $\pm$ 0.01}} & \shortstack{0.95 \\ {\tiny $\pm$ 0.01}} & \shortstack{0.96 \\ {\tiny $\pm$ 0.01}} & \shortstack{\textbf{0.80} \\ {\tiny $\pm$ 0.01}} \\
\bottomrule
\end{tabular}
\caption{RMSE for combinations of training and test coarse-graining operators. Rows correspond to the operator used during training and columns to the operator used during testing. Values are reported with their 95\% confidence interval ($\pm$ half-width). Bold values on the diagonal indicate the matched training and test operator.}
\label{tab:cerra_cross_comp_rmse}

\par\footnotesize Units: $R_{\mathrm{SW}}$ in W\,m$^{-2}$, $T_{2m}$ in K, $Pr$ in mm\,day$^{-1}$, and wind components in m\,s$^{-1}$.
\end{table*}

\begin{figure*}[htbp]
    \centering
    \includegraphics[width=\textwidth]{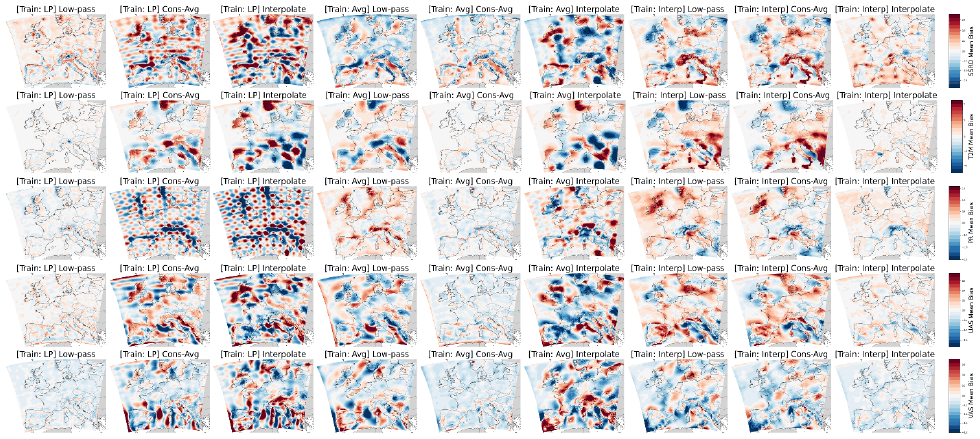}
    \caption{Cross-operator evaluation of the downscaling model. Bias maps. Each row corresponds to a variable, columns 1--3: training with low-pass, evaluation: low-pass, conservative area averaging, bilinear interpolation. Columns 4--6: training with conservative area averaging, evaluation operators are in the same order. Columns 7--9: training with bilinear interpolation, evaluation operators are in the same order.}\label{fig:pred-cross-biases}
\end{figure*}

Table~\ref{tab:cerra_cross_comp_rmse} reports the RMSE for the cross-operator evaluation, where the model is trained with one operator and evaluated with all of them. The results show that the model is sensitive to the degradation operator used to construct the predictor, where the RMSE significantly increases when the operator used for inference is different from the one used for training. The low-pass operator is the most sensitive to a change in the degradation operator, while bilinear interpolation is the least sensitive, but with the lowest overall performance. This is consistent with the direct comparison results as during training, the model expected better quality predictors from the low-pass operator, and therefore is less robust to a change in the degradation operator. Figure~\ref{fig:pred-cross-biases} confirms that the model trained with the low-pass operator struggles more to adapt to the other two operators, especially for precipitation and surface shortwave radiation.

\begin{figure*}[htbp]
    \centering
    \includegraphics[width=\textwidth]{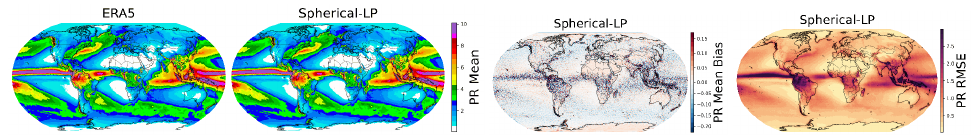}
    \caption{Downscaling configuration (ERA5 vs predicted precipitation fields): Mean, bias and RMSE for the spherical low-pass operator.}\label{fig:era5_predictions}
\end{figure*}

For the spherical experiment, we did not train the model on all operators, as it is computationally expensive, and it is not necessary to validate the main hypothesis of the paper, however, we did train the model on the spherical low-pass operator as it is not a commonly used operator. Figure~\ref{fig:era5_predictions} shows the mean, bias and RMSE for the spherical low-pass operator, and shows similar patterns as in the direct comparison~\ref{fig:era5_degradation}.
\subsection{Regional ERA5}\label{subsec:era5_lambert}
The spectral low-pass operator used for the Cartesian experiment (Appendix~\ref{app:cartesian_lowpass}) is defined through a separable Fourier-domain transfer function, which presupposes a grid with uniform physical spacing along each array axis: array index and physical distance must be linearly related for a discrete Fourier mode to correspond to a well-defined physical wavenumber, and for a single cutoff expressed in array-index space to correspond to a single physical cutoff wavenumber everywhere in the domain. ERA5's native grid is regular in longitude and latitude, not in physical distance: at fixed longitude spacing $\Delta\lambda$, the physical zonal distance $R\cos\varphi\,\Delta\lambda$ shrinks with latitude, so a fixed number of grid points per cutoff wavelength corresponds to a different physical wavelength at every latitude. Applying the Cartesian spectral low-pass operator directly to array indices on this grid would therefore filter progressively coarser physical scales toward the poles of the regional domain than at its equatorward edge, rather than a single, well-defined nominal resolution.

This is not an issue for the global spherical experiment (Section~\ref{subsec:direct_effect}), which instead uses a spherical-harmonic expansion (Appendix~\ref{app:spherical_lowpass}): degree $\ell$ maps to a well-defined physical wavenumber $k_\ell$ irrespective of latitude, so the cutoff is applied consistently over the whole sphere without requiring the underlying array to be regularly spaced in physical distance. For a limited regional domain, however, a spherical-harmonic transform is a global, whole-sphere construction and is not directly applicable to a windowed subset in the same way that the regional Fourier transform is used for CERRA (Section~\ref{subsec:methods_padding}).

\begin{figure*}
    \centering
    \includegraphics[width=0.8\textwidth]{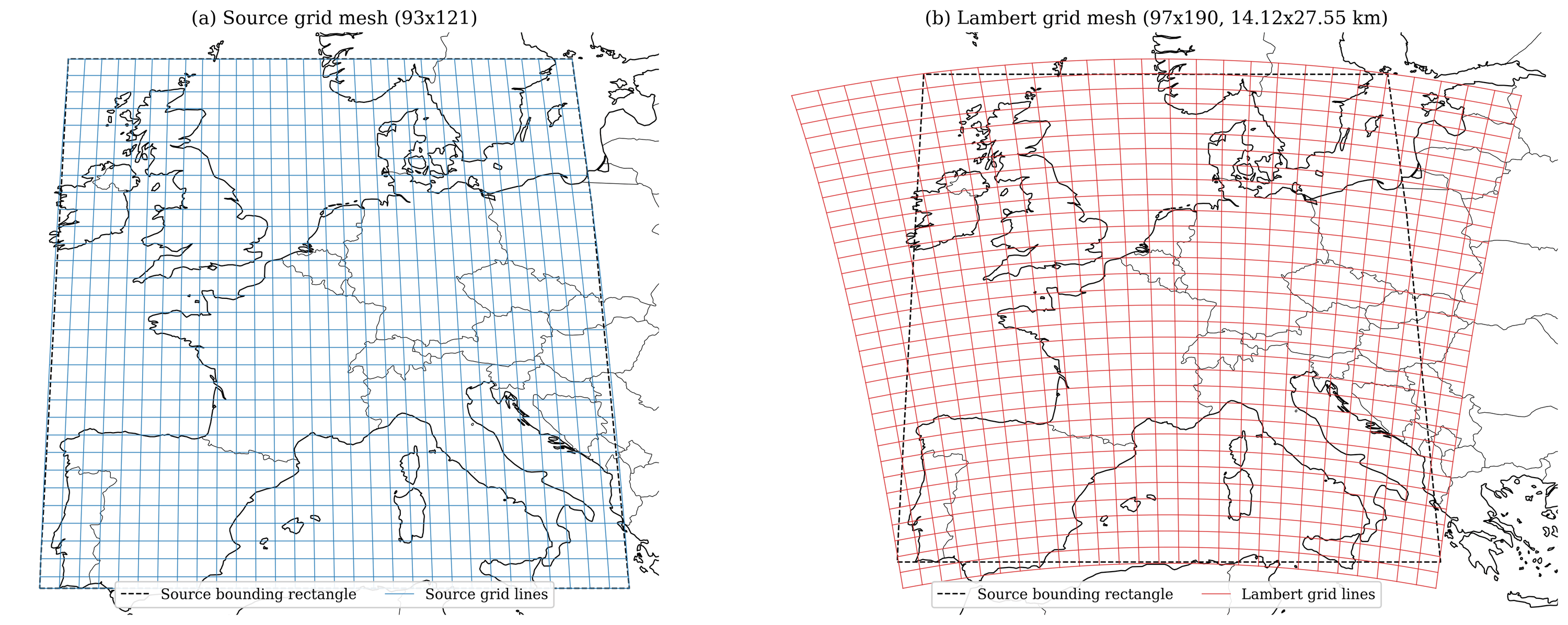}
    \caption{Regional ERA5 grid transformation to Lambert projection. Left: ERA5 grid. Right: Lambert projection. The Lambert projection is necessary to apply the spectral low-pass operator, which requires a Cartesian grid.}\label{fig:era5_lambert}
\end{figure*}

To apply a Cartesian-style spectral low-pass operator to a regional ERA5 subset, the ERA5 fields are therefore first resampled from their native longitude--latitude grid onto a regular Lambert conformal conic projection (Figure~\ref{fig:era5_lambert}), the same way climate data are interpolated to the CERRA grid. On the Lambert grid, physical distance, grid spacing, and Fourier wavenumbers coincide by construction, so the same spectral low-pass implementation and cutoff definition used for CERRA (Appendix~\ref{app:cartesian_lowpass}) apply without the latitude-dependent inconsistency described above.
This reprojection is not without cost, and the resulting Cartesian-style comparison should be read with that in mind. Resampling from the native ERA5 grid to the Lambert grid is itself an interpolation step. As shown in Section~\ref{subsec:direct_effect}, the interpolation from native HadGEM3-GC3.1-LM to the CERRA grid already introduces small chequerboard artefacts. However, as shown in Figure~\ref{fig:cartesian_degradation_lr_autocorr}, the pre-degradation step removes these artefacts.
\subsection{Synthesis and discussion}\label{subsec:synthesis}
The cross-operator experiment tests the hypothesis that a downscaling model's performance is optimised for the specific degradation operator used to construct its training predictors, and degrades when that operator changes between training and inference. The results support this hypothesis: the matched configuration gives the best performance, and the penalty under a mismatched predictor is operator-dependent. The low-pass operator, while giving the best matched performance, is the most sensitive to a predictor-construction mismatch; bilinear interpolation, the weakest operator in matched configuration, is the most robust.

The results answer the three questions raised in Section~\ref{sec:introduction}.
\begin{enumerate}
    \item \emph{How do degradation procedures impact the predictor?} The operators differ substantially in both statistical and spectral properties. The low-pass operator generally preserves the reference statistics most closely. These differences are variable-dependent: precipitation and surface shortwave radiation are more affected than the other variables. 
    \item \emph{How does the operator impact the learned downscaling model?} Predictor-level differences propagate into the downscaling model: the operator artefacts observed directly on the degraded predictors are preserved after training.
    \item \emph{How robust is the model to a change of operator?} The sensitivity of a trained model to a change in the degradation procedure between training and inference is real but not uniform across operators and variables. The artefacts introduced by the degradation methods can substantially degrade the behaviour of a model trained with a different operator.
\end{enumerate}

One caveat concerns the interpretation of conservative area averaging. The method is conservative only in the narrow sense that its forward overlap weights reproduce the exact area-weighted mean of the source field within each destination cell; the subsequent bilinear restoration of that coarse field back to the high-resolution grid is a separate step and is not itself conservative. The name therefore describes the construction of the forward weights rather than a guaranteed property of the operator as delivered to the model. On the Cartesian CERRA domain this distinction is immaterial in practice: the restoration step introduces no measurable mean bias, so the delivered, restored predictor is empirically conservative end-to-end (zero bias for every variable in Table~\ref{tab:cerra_stats_bias_rmse_acc_rov}). On the longitude--latitude grid, the same restoration step does leave a small but systematic bias (Table~\ref{tab:era5_sphere_stats_bias_rmse_acc_rov}), even though the forward overlap weights are defined identically from true physical cell areas; for this reason the conservative area-averaging operator is not included in the spherical experiment. The low-pass operator is almost conservative in the sense that it preserves the mean bias, but it is not exactly conservative and is not designed to be.

Overall, the degradation operator is not a neutral preprocessing choice: it changes the predictor, propagates into the learned model, and determines how robust that model is to a change of coarse-graining procedure.
\section{Conclusion}\label{sec:conclusion}
Treating the construction of the coarse predictor as an explicit experimental factor, we find that the degradation operator shapes both the predictor and the downscaling model at a common nominal resolution. In the direct comparison, spectral low-pass filtering attains the best RMSE, anomaly correlation and ratio of variances for every variable and reference. The bilinear restoration step imprints a chequerboard pattern on the RMSE and ACC fields of the interpolation and conservative-averaging predictors; this pattern is less pronounced for the smoother wind components, absent from the temperature RMSE maps but still visible in the temperature ACC maps, and largest for the intermittent precipitation and surface shortwave radiation. 

After training, the ranking is partly retained: an otherwise identical flow-matching model performs best with low-pass predictors but recovers a substantial part of the operator-induced loss, and the restoration artefacts remain visible in the downscaled RMSE and ACC fields. 
Cross-operator evaluation inference using a different degradation method is risky and could ruin model performance; the low-pass-trained model is the most sensitive to a change of operator, bilinear interpolation the most robust despite being the weakest in matched configuration. 
The operators also differ practically: while low-pass filtering accommodates non-integer scale factors, it is more expensive when computed on the fly, and requires boundary padding on limited domains; a raised-cosine periodic extension of sufficient width mitigates the resulting artefacts.
The cross-operator trade-off was established with a single architecture and on the regional Cartesian experiment; its transfer to other architectures and geometries could be explored if well motivated by the application.

A second limitation concerns the bilinear restoration of non-spectral predictors to the HR grid. This restoration is not intrinsic to degradation and may confound the operator comparison. Both strategies exist in the literature: some downscaling studies restore degraded predictors to the HR grid before training~\citep{rampalHighresolutionDownscalingInterpretable2022,wattGenerativeDiffusionbasedDownscaling2024}, whereas others do not~\citep{douryRegionalClimateModel2023,dourySuitabilityConvolutionalNeural2024}. Direct LR-to-HR training would avoid this restoration step, but it would require adapting the architecture, which is not always straightforward, especially when the scale factor is not an integer or even a power of two. Restoration keeps a common array shape and allows the same architecture and evaluation protocol to be used throughout. For the present study, restoration is therefore the appropriate choice: it holds the architecture and evaluation fixed across operators.

The results suggest that the choice of coarse-graining operator should be considered an important design decision in generative downscaling, and that low-pass filtering is a good default choice when the operator is not otherwise constrained.
\section*{Acknowledgments}
This work was funded by TotalEnergies. Computing resources and support were provided by CERFACS. The authors declare no conflict of interest.
\section*{Data and code availability}
Data are available from the Copernicus Climate Data Store (CDS) and the Earth System Grid Federation (ESGF). The code is available on GitHub at \url{https://github.com/relmonta/coarsening-downscaling} and archived on Zenodo at \url{https://doi.org/10.5281/zenodo.24837509}.
\appendix
\section{Degradation operators}\label{app:degradation_operators}
This appendix gives the mathematical details of the degradation operators used in Section~\ref{sec:results}.
\subsection{Spectral low-pass filtering}\label{app:cartesian_lowpass}
Let $\widehat{x}(k_x,k_y)=\mathcal{F}\{x\}(k_x,k_y)$ denote the two-dimensional Fourier transform. 
Consider a continuous field $x(x,y)$ sampled on a Cartesian grid. Sampling replicates the continuous Fourier spectrum with periods $1/\Delta x$ and $1/\Delta y$. 
For a target coarse grid with spacings $\Delta x_{\mathrm{LR}}$ and $\Delta y_{\mathrm{LR}}$, according to the Nyquist criterion the Fourier modes that can be represented without aliasing are those with wavenumbers
\begin{equation}
    \mathcal{K}_{\mathrm{LR}}
    =
    \left\{
        (k_x,k_y):
        |k_x|\leq\frac{1}{2\Delta x_{\mathrm{LR}}},
        \,
        |k_y|\leq\frac{1}{2\Delta y_{\mathrm{LR}}}
    \right\},
    \label{eq:nyquist_cartesian}
\end{equation}
For the Cartesian CERRA experiment, with $\Delta x_{\mathrm{LR}}=\Delta y_{\mathrm{LR}}=\SI{250}{\kilo\metre}$,
\begin{equation}
    k_{c} = \frac{1}{2\Delta x_{\mathrm{LR}}} = 2\times10^{-3}~\mathrm{cycles\,km^{-1}}.
\end{equation}
For the filtering operation, we choose a separable low-pass mask $H(k_x,k_y)$ rather than a radial cutoff $\sqrt{k_x^2+k_y^2}\leq k_{c}$, which is rotationally isotropic but stricter than Eq.~\ref{eq:nyquist_cartesian}.
\begin{equation}
\begin{split}
    \widehat{x}_{\mathrm{LP}}(k_x,k_y) &= H(k_x,k_y)\widehat{x}(k_x,k_y),\\
    H(k_x,k_y) &= H_x(k_x)H_y(k_y).
\end{split}
\end{equation}
For either direction, let $k_c$ denote the nominal Nyquist cutoff and $\alpha\in[0,1)$ the fractional taper width, with transition limits $k_{\mathrm{low}}=k_c(1-\alpha)$ and $k_{\mathrm{high}}=k_c(1+\alpha)$. The directional filter is
\begin{equation}
H_d(k)=
\left\{\begin{array}{@{}l@{\;}l@{}}
1,& |k|<k_{\mathrm{low}}, \\[4pt]
\dfrac{1}{2}\left[1+\cos\!\left(\pi\dfrac{|k|-k_{\mathrm{low}}}{k_{\mathrm{high}}-k_{\mathrm{low}}}\right)\right],& k_{\mathrm{low}}\leq |k|\leq k_{\mathrm{high}}, \\[8pt]
0,& |k|>k_{\mathrm{high}},
\end{array}\right.
\end{equation}
for $d\in\{x,y\}$; $\alpha=0$ reduces this to a hard directional cutoff. 

\begin{figure*}
    \centering
    \includegraphics[width=\textwidth]{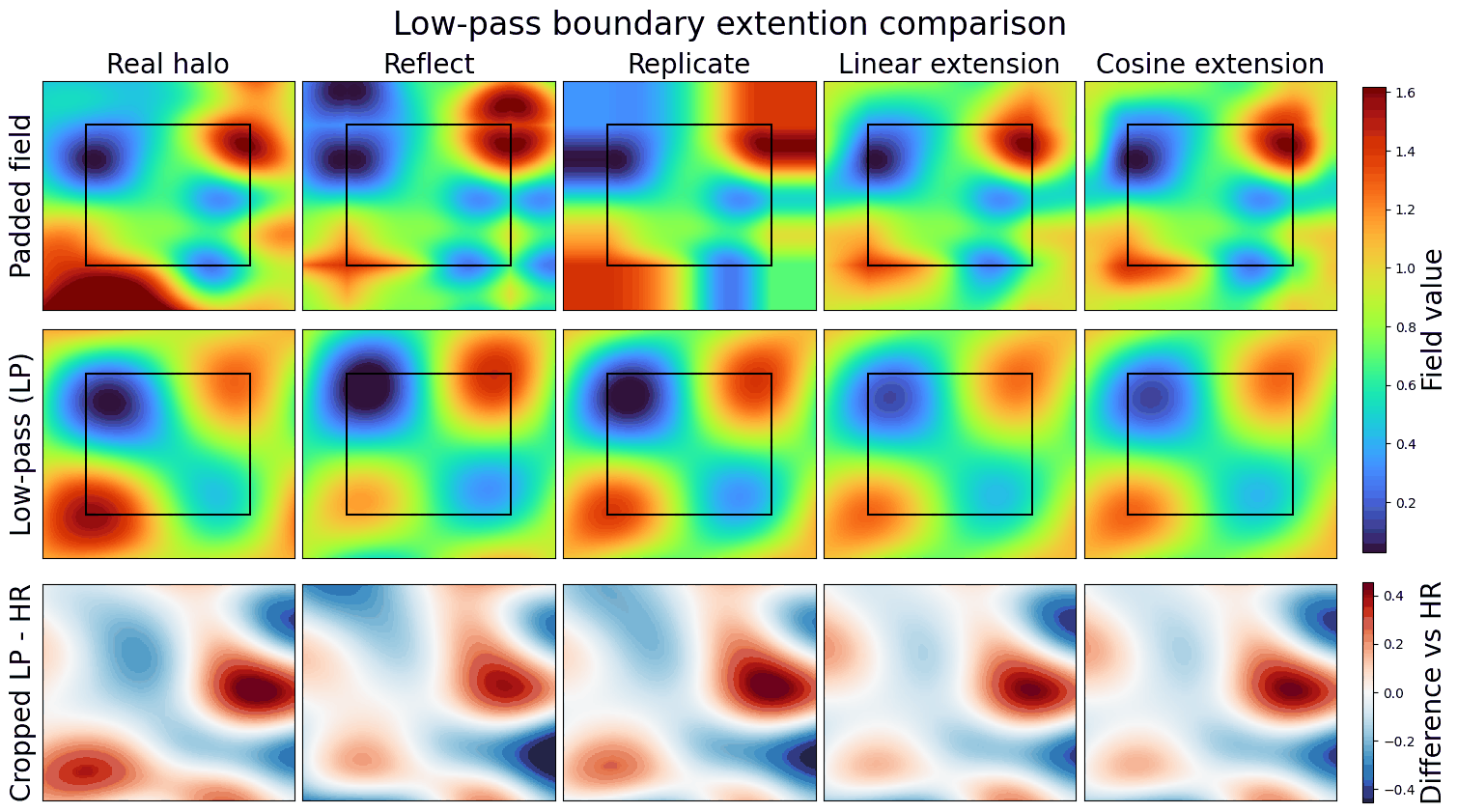}
    \caption{The different padding methods tested for the Cartesian low-pass degradation. The top row shows the original field with the added padding, the middle one shows the filtered field, and the bottom one shows the difference between the original and filtered fields. The different padding methods are: real halo (extension of the original field), reflection, replication, linear periodic extension, and raised-cosine periodic extension.}\label{fig:padding_methods}
\end{figure*}
\begin{figure*}
    \centering
    \includegraphics[width=0.8\textwidth]{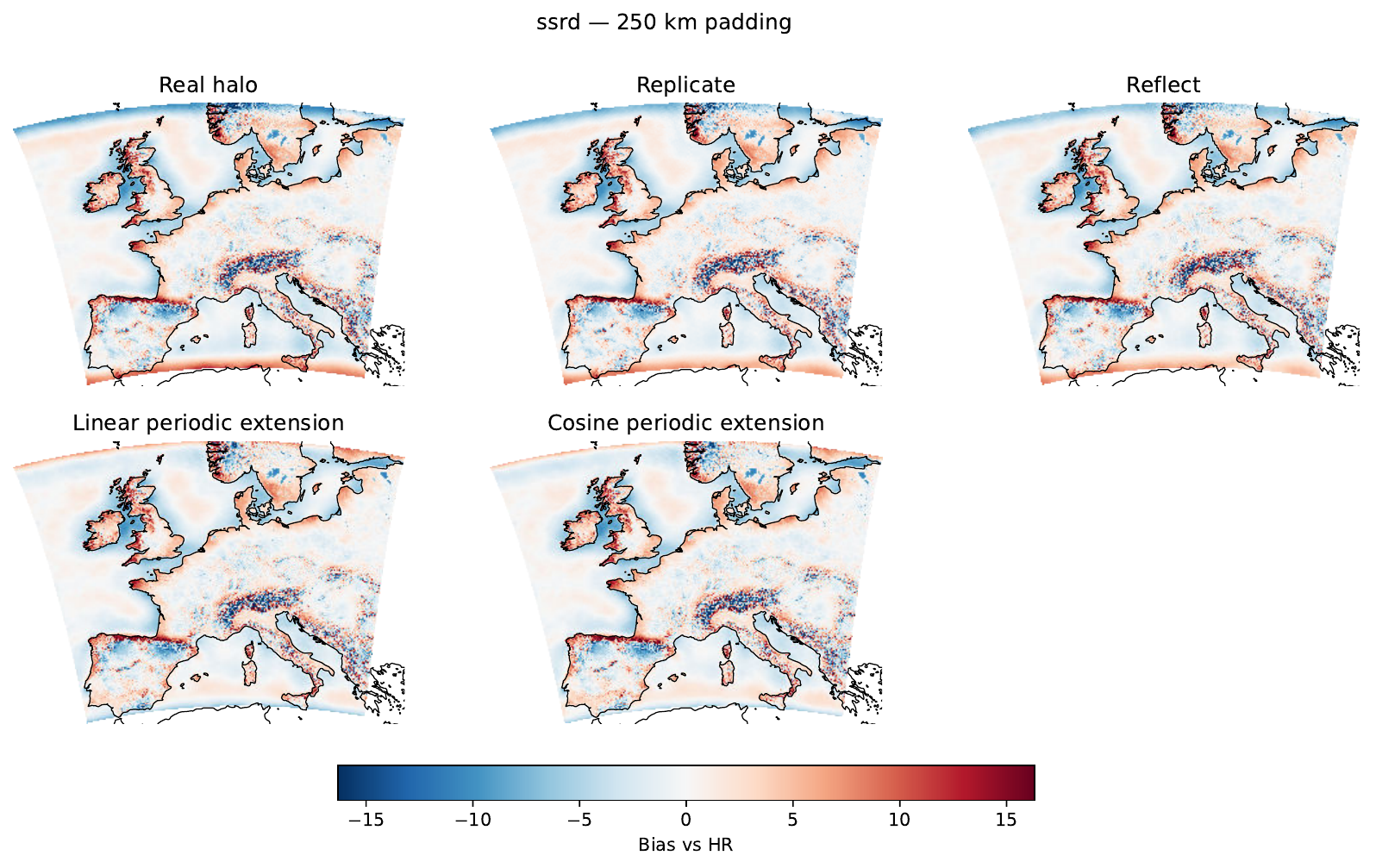}
    \caption{The effect of different padding methods on the Cartesian low-pass degradation for the SSRD field using a \SI{250}{\kilo\metre} padding.}\label{fig:spatial_effect_padding}
\end{figure*}
\begin{figure*}
    \centering
    \includegraphics[width=\textwidth]{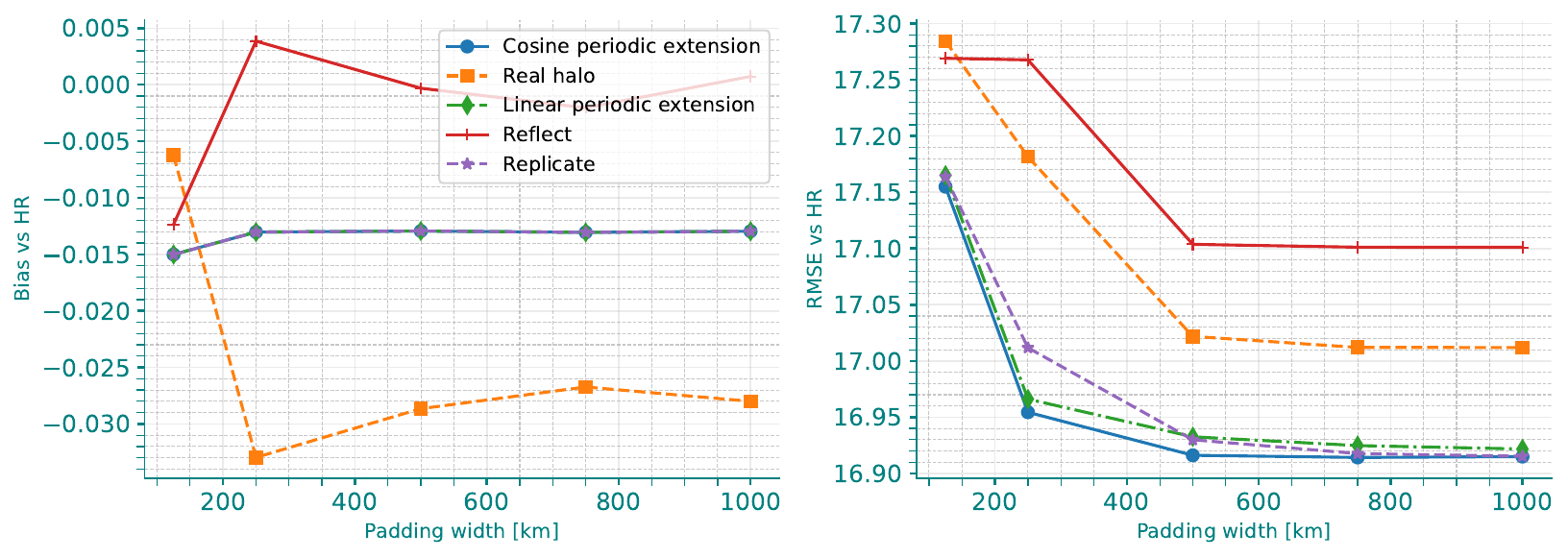}
    \caption{Sensitivity analysis of the Cartesian low-pass degradation to the padding width for the SSRD field. Left panel shows the bias and right panel shows the RMSE between the filtered and original HR fields, for a range of padding widths. The raised-cosine periodic extension is the method adopted in Section~\ref{sec:results}.}\label{fig:convergence_padding_methods_ssrd}
\end{figure*}
However, the input array is expected to be periodic in both directions. Although this condition is rarely satisfied in practice, the Fourier transform can still be applied to a non-periodic array; depending on the content of the array, this can introduce spurious high-frequency components and oscillations around the boundaries. To mitigate these effects, we apply a padding strategy to the input array before filtering.

\paragraph{Raised-cosine periodic extension.}
Let \(x_0,\ldots,x_{N-1}\) denote a row (or column) of the field, \(P\) the padding width in grid points, and
\begin{equation}
    m=\frac{x_0+x_{N-1}}{2}.
    \label{eq:periodic_midpoint}
\end{equation}
For \(s=1,\ldots,P\), the left and right padding samples are
\begin{equation}
    \begin{aligned}
        x_{-s} &= x_0+(m-x_0)\,w_s,\\
        x_{N-1+s} &= x_{N-1}+(m-x_{N-1})\,w_s,\\
        w_s &= \frac{1}{2}\left[1-\cos\left(\pi\frac{s}{P}\right)\right].
    \end{aligned}
    \label{eq:cosine_periodic_pad}
\end{equation}
At \(s=P\), both extensions reach the common value \(m\), so the padded array is periodic; since \(w'(P)=0\), the continuous extension is \(C^1\) across the periodic seam. This differs from reflection, which extends the field by even symmetry (and is naturally paired with a DCT) but does not make the two opposite edges coincide; an FFT of a reflected array therefore still sees the original opposite-edge discontinuity. The extension is applied successively along both spatial dimensions.

Figure~\ref{fig:padding_methods} shows the different padding methods tested for the Cartesian low-pass degradation and Figure~\ref{fig:spatial_effect_padding} illustrates their effect on the SSRD field using a \SI{250}{\kilo\metre} padding. Figure~\ref{fig:convergence_padding_methods_ssrd} shows that the raised-cosine periodic extension has the lowest RMSE and bias for the SSRD field, and that the performance converges for a padding width of \SI{750}{\kilo\metre}; this configuration was therefore used for the low-pass degradation in Section~\ref{sec:results}.

The complete operation is then 
\begin{equation}
    x_{\mathrm{LP}} = \mathcal{F}^{-1}\left[H_x(k_x)H_y(k_y)\,\mathcal{F}\{x_{\mathrm{pad}}\}\right],
\end{equation}
where \(x_{\mathrm{pad}}\) is the padded input array constructed with Eq.~\eqref{eq:cosine_periodic_pad}, and the added padding is removed after the Fourier inverse transform \(\mathcal{F}^{-1}\).
\begin{figure}
    \centering
    \includegraphics[width=0.6\linewidth]{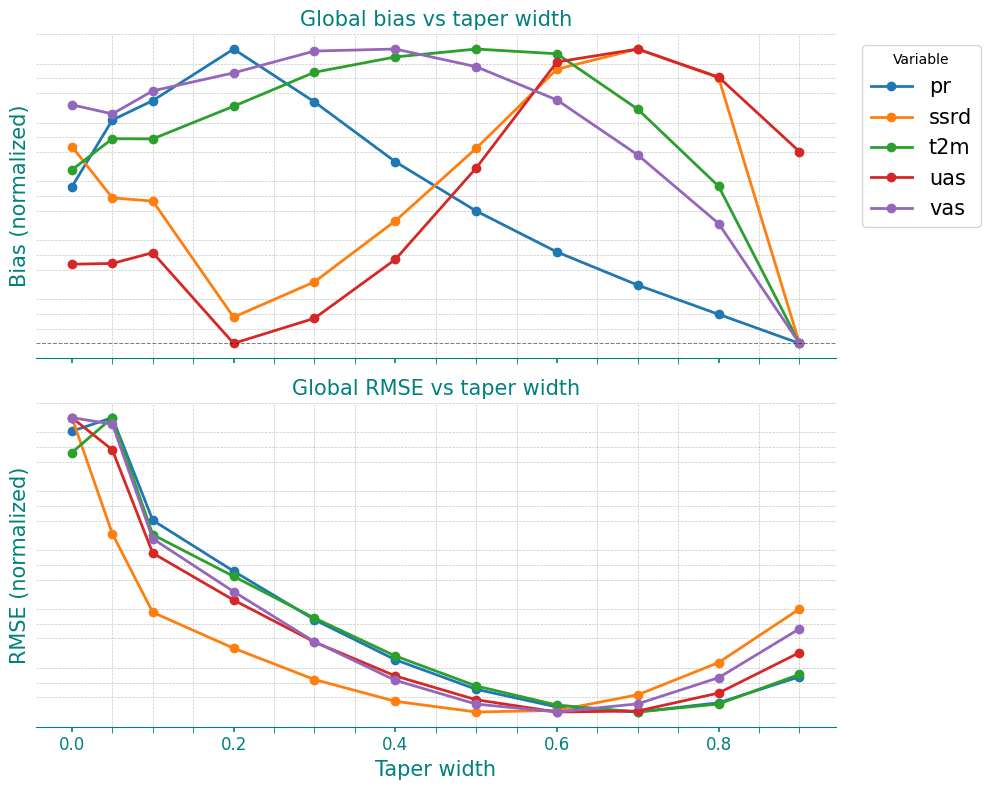}
    \caption{Sensitivity of the Cartesian low-pass degradation to the cosine taper width $\alpha$. The top panel shows the bias and the lower panel shows the RMSE between the filtered and original HR fields, for a range of $\alpha$ values.}\label{fig:taper_width_cerra}
\end{figure}
Despite not being as critical as the padding width, we performed a sensitivity analysis on the spectral taper width $\alpha$ (see Figure~\ref{fig:taper_width_cerra}); $\alpha=0.6$ was optimal in terms of RMSE between the filtered and original HR fields, but we limited the taper to $\alpha=0.5$ that has similar RMSE scores, to avoid excessive loss of energy before the cutoff and to limit the leakage of high-frequency energy into the stopband.
\subsection{Conservative Cartesian averaging}\label{app:cartesian_conservative}
Let the input contain $N$ cells along one coordinate and the target $M$ cells over the same physical extent. With source edges $e_i^{\mathrm{src}}=i$ ($i=0,\ldots,N$) and uniformly spaced destination edges $e_j^{\mathrm{dst}}=j\,N/M$ ($j=0,\ldots,M$), the one-dimensional overlap between source cell $i$ and destination cell $j$ is
\begin{equation}
    o_{ji}
    =
    \max\left[0,\;
        \min\!\left(e_{j+1}^{\mathrm{dst}}, e_{i+1}^{\mathrm{src}}\right)
        -
        \max\!\left(e_j^{\mathrm{dst}}, e_i^{\mathrm{src}}\right)
    \right].
\end{equation}
With destination width $\Delta e_j^{\mathrm{dst}}=e_{j+1}^{\mathrm{dst}}-e_j^{\mathrm{dst}}$, the normalised weights $w_{ji}=o_{ji}/\Delta e_j^{\mathrm{dst}}$ satisfy $\sum_i w_{ji}=1$. Because the Cartesian grid is separable, the two-dimensional coarse value is
\begin{equation}
    x^{\mathrm{Cons\text{-}Avg}}_{pq}
    =
    \sum_{i=0}^{N_y-1}\sum_{j=0}^{N_x-1}
    w^{(y)}_{pi}\,w^{(x)}_{qj}\,x_{ij},
\end{equation}
equivalent, on a regular Cartesian grid with constant cell area, to weighting by the exact physical area overlap of source and destination cells. The implementation sets $M_y=\mathrm{round}(N_y/S)$, $M_x=\mathrm{round}(N_x/S)$ with \[S\simeq45.45\]; the coarse-stage averaging is conservative, but the subsequent bilinear restoration to $(N_y,N_x)$ is not itself conservative, but still shows zero mean bias relative to the original HR field as reported in Section~\ref{subsec:direct_effect}.
\subsection{Bilinear interpolation}\label{app:cartesian_interpolation}
For a sampling point at normalised local coordinates $\alpha,\beta\in[0,1]$ within a cell,
\begin{equation}
\begin{split}
    x_{\mathrm{Int}}(x,y) ={}& (1-\alpha)(1-\beta)x_{00}
    + \alpha(1-\beta)x_{10}\\
    & + (1-\alpha)\beta x_{01}
    + \alpha\beta x_{11}.
\end{split}
\end{equation}
The implementation first interpolates the HR field directly to $\left(\mathrm{round}(N_y/S),\mathrm{round}(N_x/S)\right)$ and then back to $(N_y,N_x)$, corners aligned in both steps. 
\subsection{Average pooling}\label{app:cartesian_pooling}
The average pooling operator is the same as the PyTorch \texttt{AvgPool2d} function with sliding window of size $S\times S$ and stride $S$, followed by a bilinear restoration to the original HR grid.
\subsection{Spherical low-pass filter}\label{app:spherical_lowpass}
Let $x(\varphi,\lambda)$ be expanded in spherical harmonics,
\begin{equation}
    x(\varphi,\lambda) = \sum_{\ell=0}^{L}\sum_{m=-\ell}^{\ell} a_{\ell m}\, Y_\ell^m(\varphi,\lambda),
\end{equation}
with $a_{\ell m}$ the coefficient of degree $\ell$ and order $m$, and $L$ the truncation degree of the transform. The filtered field applies a response $H_{\ell m}$ acting on both the degree $\ell$ and the order $m$ of each mode,
\begin{equation}
    a_{\ell m}^{\mathrm{LP}} = H_{\ell m}\, a_{\ell m},
    \quad
    x_{\mathrm{LP}}(\varphi,\lambda) = \sum_{\ell=0}^{L}\sum_{m=-\ell}^{\ell} H_{\ell m}\, a_{\ell m}\, Y_\ell^m(\varphi,\lambda).
\end{equation}
The degree $\ell$ is associated with the physical cyclic total wavenumber
\begin{equation}
    k_\ell = \frac{\sqrt{\ell(\ell+1)}}{2\pi R},
    \label{eq:sphere_degree_wavenumber}
\end{equation}
and the order $m$ bounds the zonal structure: a mode $(\ell,m)$ has $|m|$ oscillations around a full longitude circle, i.e.\ a zonal wavelength $2\pi R/|m|$ at the equator. Because the low-pass acts on both indices, it is the spherical analogue of the separable Cartesian filter (Appendix~\ref{app:cartesian_lowpass}): the response is the product of a degree taper and an order taper,
\begin{equation}
    H_{\ell m} = H_\ell\, H_m.
\end{equation}
For the global ERA5 experiment, the target grid spacing is \(\Delta\lambda_{\mathrm{LR}} = \Delta\varphi_{\mathrm{LR}} = 2.25^{\circ}\), corresponding to about 250 km at the equator. The degree cutoff $\ell_c$ corresponding to the meridional Nyquist wavenumber $k_c = 1/(2\Delta\varphi_{\mathrm{LR}})$ solves $\ell_c(\ell_c+1) = (2\pi R k_c)^2$, i.e.
\begin{equation}
    \ell_c = \frac{-1+\sqrt{1+4(2\pi R k_c)^2}}{2} \;\approx\; 2\pi R k_c
    \quad\text{for } \ell_c \gg 1.
\end{equation}
The order cutoff is set by the zonal Nyquist limit of the LR grid: for longitude spacing $\Delta\lambda_{\mathrm{LR}}$ the largest retained order is $m_c=\pi/\Delta\lambda_{\mathrm{LR}}$ (zonal wavelengths $\ge 2R\Delta\lambda_{\mathrm{LR}}$ at the equator); since $|m|\le\ell$, the order taper is active only when $m_c<\ell_c$. By analogy with the Cartesian taper (Appendix~\ref{app:cartesian_lowpass}), a cosine transition of fractional width $\alpha$ is applied around each cutoff $d_c\in\{\ell_c,m_c\}$,
\begin{equation}
H_d=
\begin{cases}
1, & d<d_{\mathrm{low}}, \\[4pt]
\dfrac{1}{2}\left[1+\cos\!\left(\pi\dfrac{d-d_{\mathrm{low}}}{d_{\mathrm{high}}-d_{\mathrm{low}}}\right)\right], & d_{\mathrm{low}}\leq d\leq d_{\mathrm{high}}, \\[8pt]
0, & d>d_{\mathrm{high}},
\end{cases}
\end{equation}
with $d_{\mathrm{low}}=d_c(1-\alpha)$, $d_{\mathrm{high}}=d_c(1+\alpha)$, and $d\in\{\ell,m\}$.
\begin{figure}
    \centering
    \includegraphics[width=0.6\linewidth]{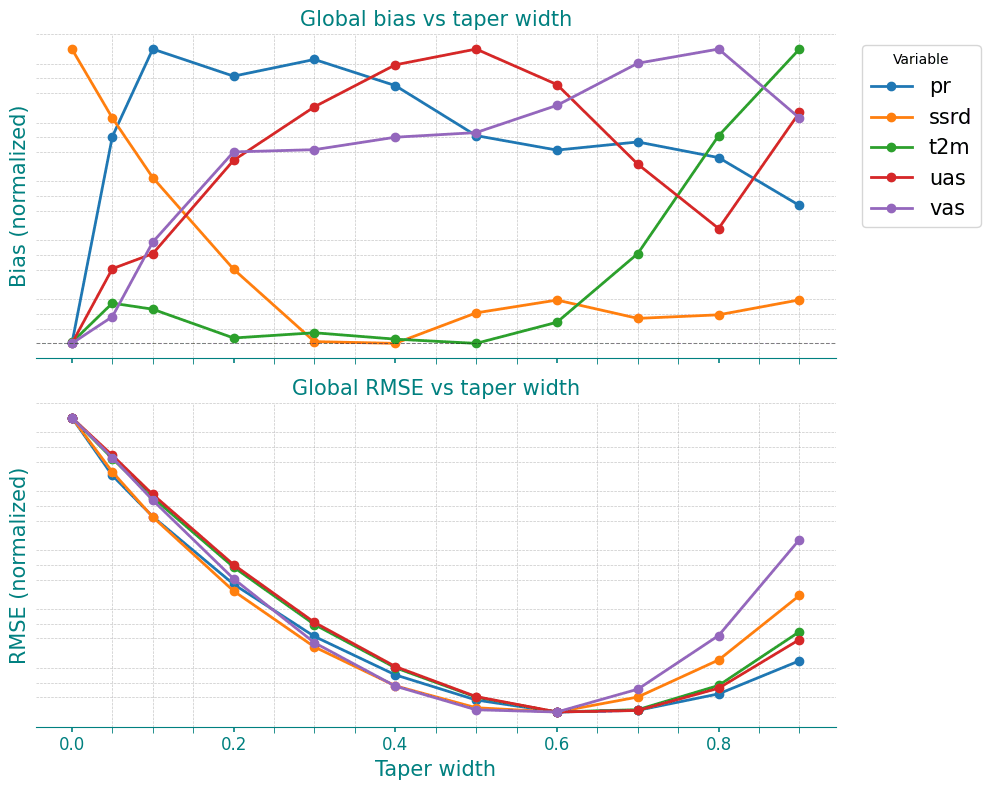}
    \caption{Sensitivity of the spherical low-pass degradation to the cosine taper width $\alpha$. The top panel shows the bias and the lower panel shows the RMSE between the filtered and original HR fields, for a range of $\alpha$ values.}\label{fig:taper_width_global}
\end{figure}
\noindent The taper width $\alpha$ is set to the same value as in the Cartesian case (see Figure~\ref{fig:taper_width_global}). Unlike the Cartesian low-pass filter (Appendix~\ref{app:cartesian_lowpass}), the spherical low-pass filter is applied directly on the native global grid.
\section{Additional direct-comparison figures}\label{app:additional_figures}
\subsection{Cartesian (CERRA) experiment}\label{app:cerra_direct_figures}
\begin{figure*}[htbp]
    \centering
    \includegraphics[width=\textwidth]{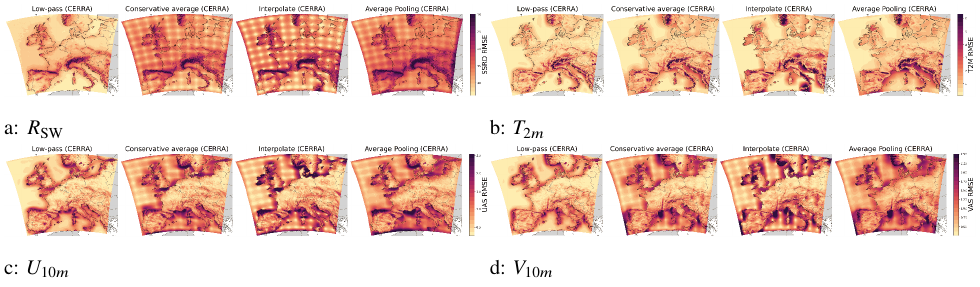}
    \caption{Training configuration (CERRA vs degraded CERRA): RMSE maps for the remaining variables and operators.}\label{fig:cerra_rmse_train}
\end{figure*}

\begin{figure*}[htbp]
    \centering
    \includegraphics[width=\textwidth]{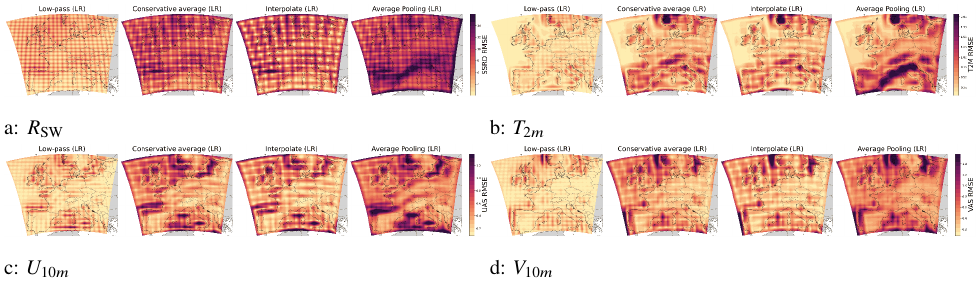}
    \caption{Inference configuration (HadGEM3-GC3.1-LM vs degraded HadGEM3-GC3.1-LM): RMSE maps for the remaining variables and operators.}\label{fig:cerra_rmse_infer}
\end{figure*}

\begin{figure*}[htbp]
    \centering
    \includegraphics[width=\textwidth]{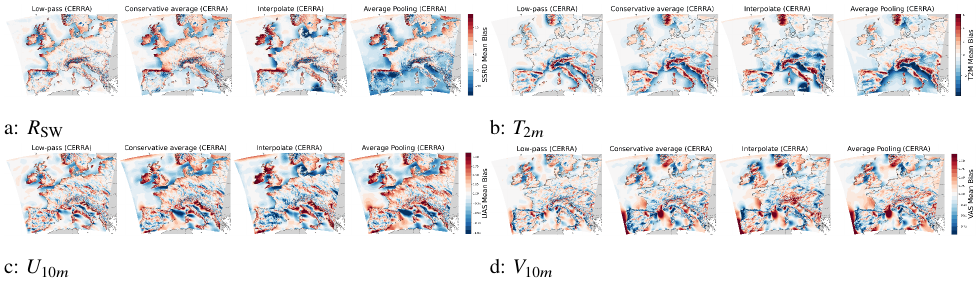}
    \caption{Training configuration (CERRA vs degraded CERRA): Bias maps for the remaining variables and operators.}\label{fig:cerra_bias_train}
\end{figure*}

\begin{figure*}[htbp]
    \centering
    \includegraphics[width=\textwidth]{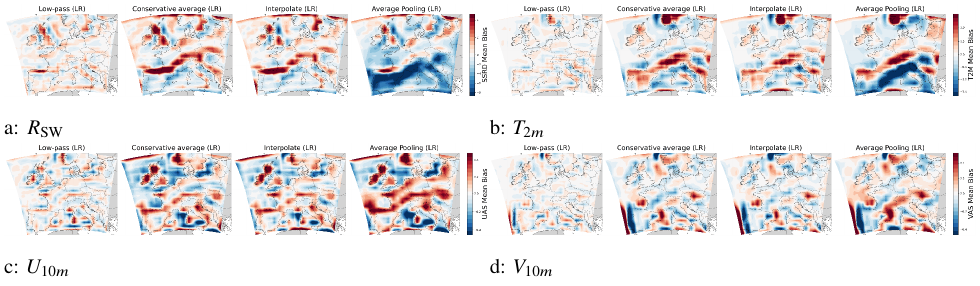}
    \caption{Inference configuration (HadGEM3-GC3.1-LM vs degraded HadGEM3-GC3.1-LM): Bias maps for the remaining variables and operators.}\label{fig:cerra_bias_infer}
\end{figure*}

\begin{figure*}[htbp]
    \centering
    \includegraphics[width=\textwidth]{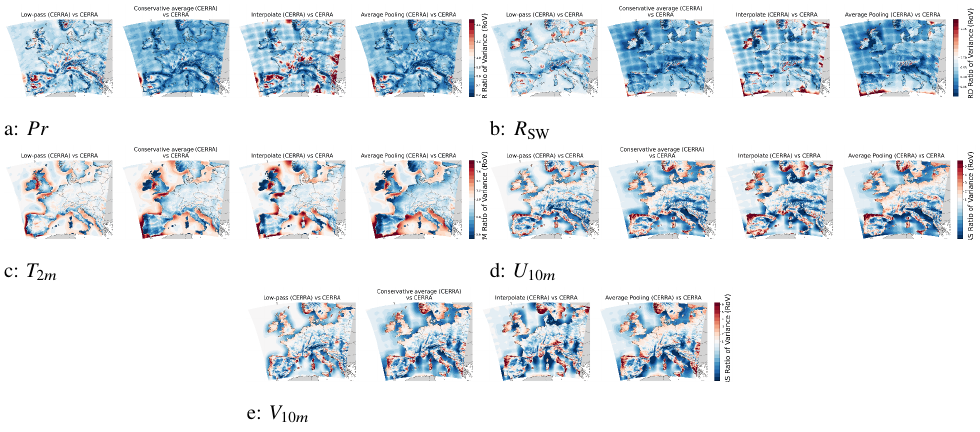}
    \caption{Training configuration (CERRA vs degraded CERRA): Ratio of variances for all variables and operators.}\label{fig:cerra_variance_ratio}
\end{figure*}

This subsection complements the Cartesian degradation statistics of Table~\ref{tab:cerra_stats_bias_rmse_acc_rov} and the precipitation figures of Section~\ref{subsec:direct_effect} (Figure~\ref{fig:cartesian_degradation}) with the bias, RMSE maps and ratio of variances for the remaining variables. Figures~\ref{fig:cerra_bias_train} and \ref{fig:cerra_bias_infer} report the bias maps, Figures~\ref{fig:cerra_rmse_train} and \ref{fig:cerra_rmse_infer} report the RMSE maps for the training and inference configurations, respectively, and Figure~\ref{fig:cerra_variance_ratio} reports the ratio of variances for the training configuration. In every case the chequerboard signature of the bilinear restoration step is most pronounced for the bilinear-interpolation operator and, as noted in Section~\ref{subsec:direct_effect}, is less pronounced for the smoother wind fields ($U_{10m}$, $V_{10m}$) than for precipitation or surface shortwave radiation.
\subsection{Spherical (ERA5) experiment}\label{app:era5_direct_figures}
\begin{figure*}[htbp]
    \centering
    \includegraphics[width=\textwidth]{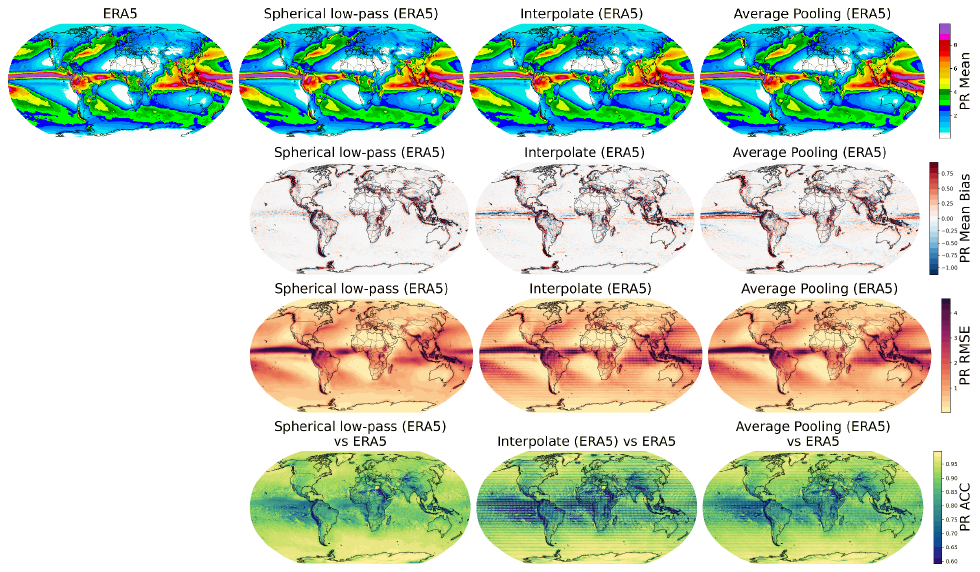}
    \caption{Training configuration (ERA5 vs degraded ERA5): Precipitation mean, bias, RMSE and ACC for the spherical low-pass filtering, bilinear interpolation, and average pooling.}\label{fig:era5_degradation}
\end{figure*}

\begin{figure*}[htbp]
    \centering
    \includegraphics[width=\textwidth]{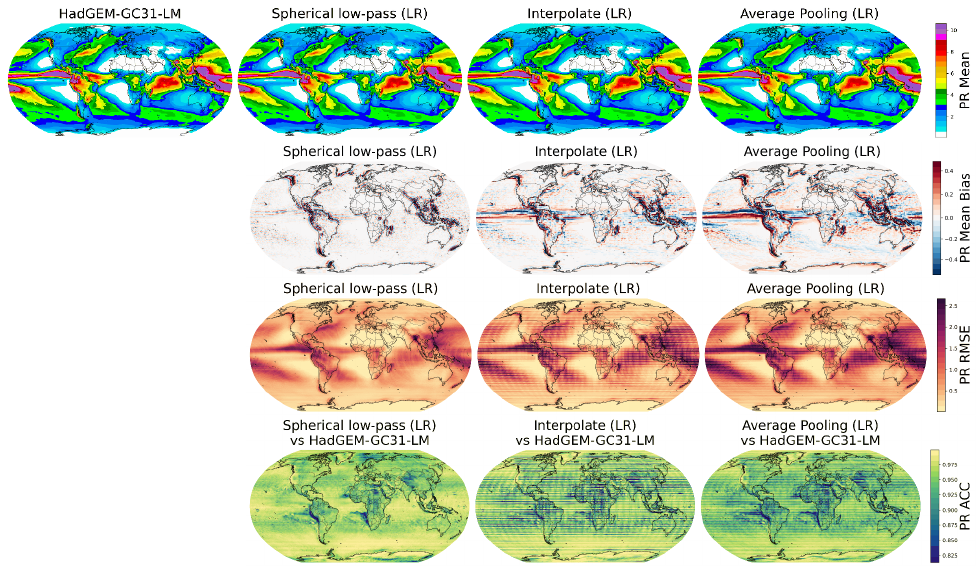}
    \caption{Inference configuration (HadGEM3-GC3.1-LM vs degraded HadGEM3-GC3.1-LM): Precipitation mean, bias, RMSE and ACC for the spherical low-pass filtering, interpolation, and average pooling.}\label{fig:era5_degradation_lr}
\end{figure*}

\begin{figure*}[htbp]
    \centering
    \includegraphics[width=\textwidth]{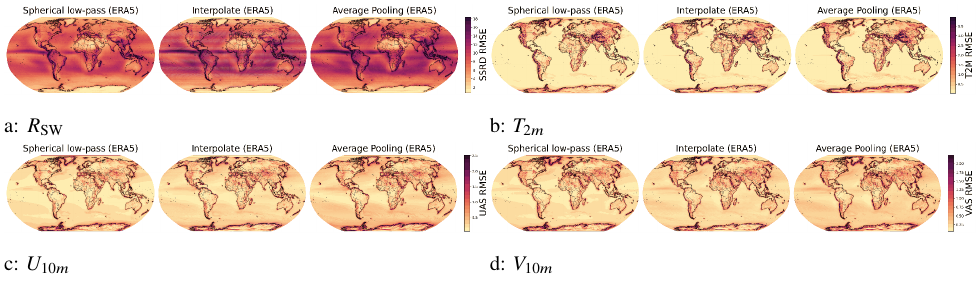}
    \caption{Training configuration (ERA5 vs degraded ERA5): RMSE maps for the remaining variables and operators.}\label{fig:era5_rmse_train}
\end{figure*}

\begin{figure*}[htbp]
    \centering
    \includegraphics[width=\textwidth]{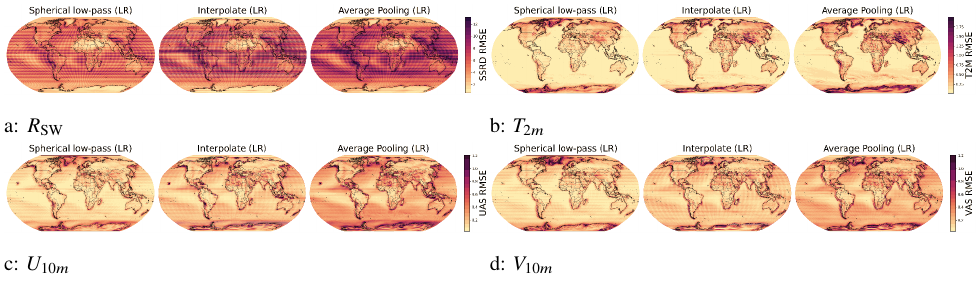}
    \caption{Inference configuration (HadGEM3-GC3.1-LM vs degraded HadGEM3-GC3.1-LM): RMSE maps for the remaining variables and operators.}\label{fig:era5_rmse_infer}
\end{figure*}

\begin{figure*}[htbp]
    \centering
    \includegraphics[width=\textwidth]{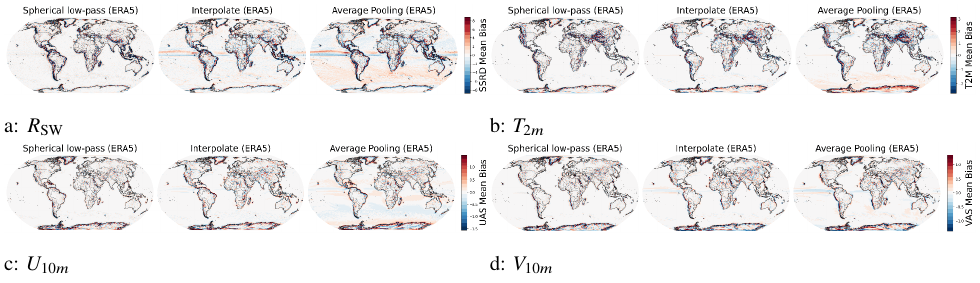}
    \caption{Training configuration (ERA5 vs degraded ERA5): Bias maps for the remaining variables and operators.}\label{fig:era5_bias_train}
\end{figure*}

\begin{figure*}[htbp]
    \centering
    \includegraphics[width=\textwidth]{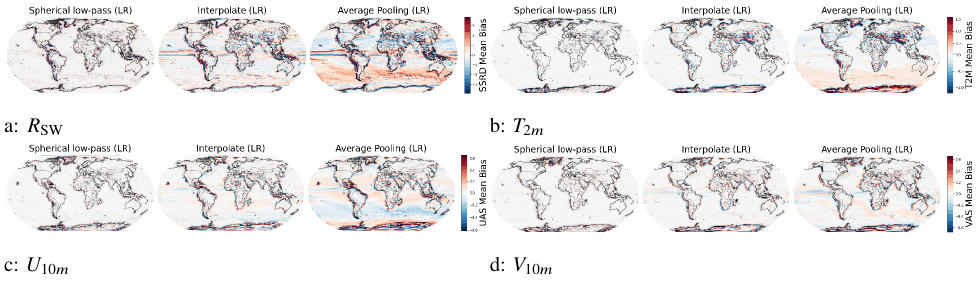}
    \caption{Inference configuration (HadGEM3-GC3.1-LM vs degraded HadGEM3-GC3.1-LM): Bias maps for the remaining variables and operators.}\label{fig:era5_bias_infer}
\end{figure*}

\begin{figure*}[htbp]
    \centering
    \includegraphics[width=\textwidth]{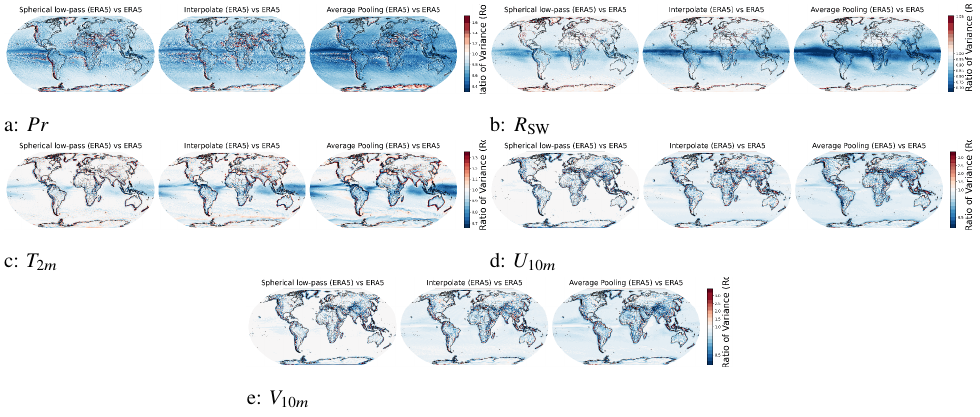}
    \caption{Training configuration (ERA5 vs degraded ERA5): Ratio of variances for all variables and operators.}\label{fig:era5_variance_ratio}
\end{figure*}

This subsection reports supplementary figures for the spherical experiment, complementing the summary statistics of Table~\ref{tab:era5_sphere_stats_bias_rmse_acc_rov} and the CERRA precipitation figures shown in Section~\ref{subsec:direct_effect} (Figure~\ref{fig:cartesian_degradation}). Figures~\ref{fig:era5_degradation} and \ref{fig:era5_degradation_lr} show the mean, bias, RMSE and ACC for the three retained operators on ERA5 precipitation fields, for both the training configuration (ERA5 vs degraded ERA5) and the inference configuration (HadGEM3-GC3.1-LM vs degraded HadGEM3-GC3.1-LM). The results are consistent with those reported in Section~\ref{subsec:direct_effect}. Figures~\ref{fig:era5_bias_train} and \ref{fig:era5_bias_infer} then report the bias maps and Figures~\ref{fig:era5_rmse_train} and \ref{fig:era5_rmse_infer} report the RMSE maps for the remaining variables for the training and inference configurations, and Figure~\ref{fig:era5_variance_ratio} reports the ratio of variances for the training configuration.
\subsection{Downscaling predictions for all variables}\label{app:pred_figures}
\begin{figure*}[htbp]
    \centering
    \includegraphics[width=\textwidth]{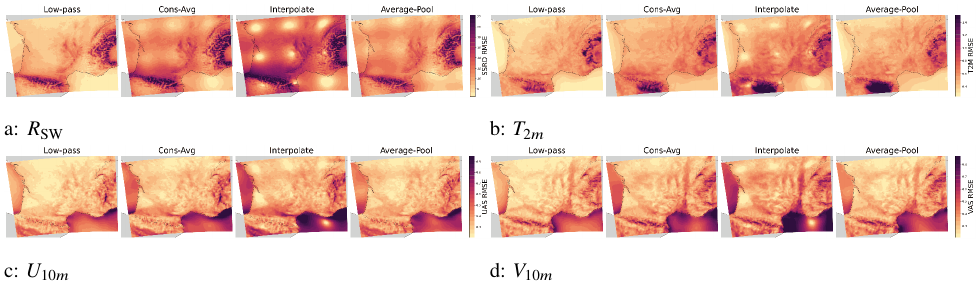}
    \caption{Downscaling configuration (CERRA vs predicted fields, ensemble mean): RMSE maps for the remaining variables and operators.}\label{fig:pred_rmse_all}
\end{figure*}

\begin{figure*}[htbp]
    \centering
    \includegraphics[width=\textwidth]{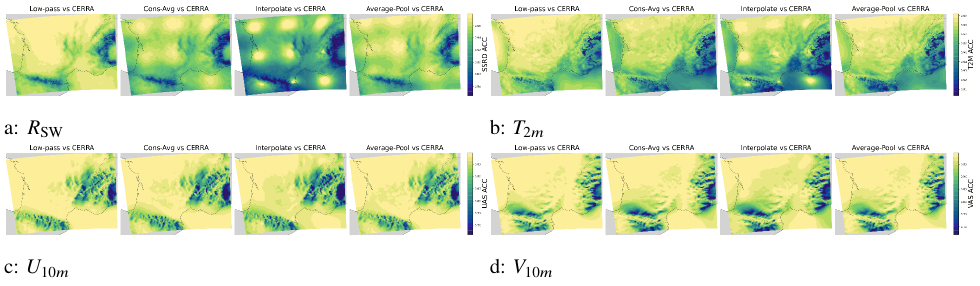}
    \caption{Downscaling configuration (CERRA vs predicted fields, ensemble mean): ACC maps for the remaining variables and operators.}\label{fig:pred_acc_all}
\end{figure*}

The ensemble-mean downscaling diagnostics of Section~\ref{subsec:downscaling} are reported here for the remaining variables, precipitation being shown in Figure~\ref{fig:cartesian_predictions}. Figures~\ref{fig:pred_rmse_all} and \ref{fig:pred_acc_all} show the RMSE and ACC maps of the predicted fields for the three retained operators. As in the direct comparison, the chequerboard signature of the bilinear restoration step is most pronounced for the bilinear-interpolation operator and is less pronounced for the smoother wind fields ($U_{10m}$, $V_{10m}$) than for precipitation or surface shortwave radiation.
\clearpage
\bibliographystyle{ametsocV6}
\bibliography{references}

\end{document}